\documentclass[10pt,letterpaper]{article}
\usepackage[letterpaper,left=70bp,right=70bp,top=64bp,bottom=66bp]{geometry}
\usepackage{amsmath,amssymb}
\usepackage{graphicx}
\usepackage{xcolor}
\usepackage{tikz}
\usetikzlibrary{arrows.meta}
\usepackage{tcolorbox}
\usepackage{titlesec}
\usepackage{booktabs}
\usepackage{float}
\usepackage{caption}
\usepackage{hyperref}

\newcommand{\PaperTitle}{MTVEdit-Bench: Benchmarking Editability and Audio-Visual Quality in Multi-Turn Video Editing}
\newcommand{\PaperAffiliation}{Lovart Research}
\newcommand{\PaperAuthors}[1]{Haofan Wang#1, Song Wu, Tianyu Lao, Yichen Gong}
\definecolor{accent}{HTML}{0088FF}
\definecolor{frameblue}{HTML}{ABD6FF}
\definecolor{abstractink}{HTML}{273047}
\definecolor{resourcelink}{rgb}{0,0.55293,0.99608}
\newcommand{\ResourceLabel}[1]{%
  {\normalfont\fontsize{8.2}{12}\selectfont #1}}
\hypersetup{pdftitle={\PaperTitle},pdfauthor={\PaperAuthors{}},
  colorlinks=true,linkcolor=accent,citecolor=accent,urlcolor=accent}

\titleformat{\section}{\sffamily\bfseries\large\color{accent}}{\thesection}{0.65em}{}
\titleformat{\subsection}{\sffamily\bfseries\normalsize}{\thesubsection}{0.65em}{}
\titlespacing*{\section}{0pt}{10pt plus 2pt}{3pt}
\titlespacing*{\subsection}{0pt}{7pt plus 1pt}{2pt}
\begin{document}
\vspace*{-54bp}
{\raggedleft
  \includegraphics[viewport=140 310 488 410,clip,width=72bp]{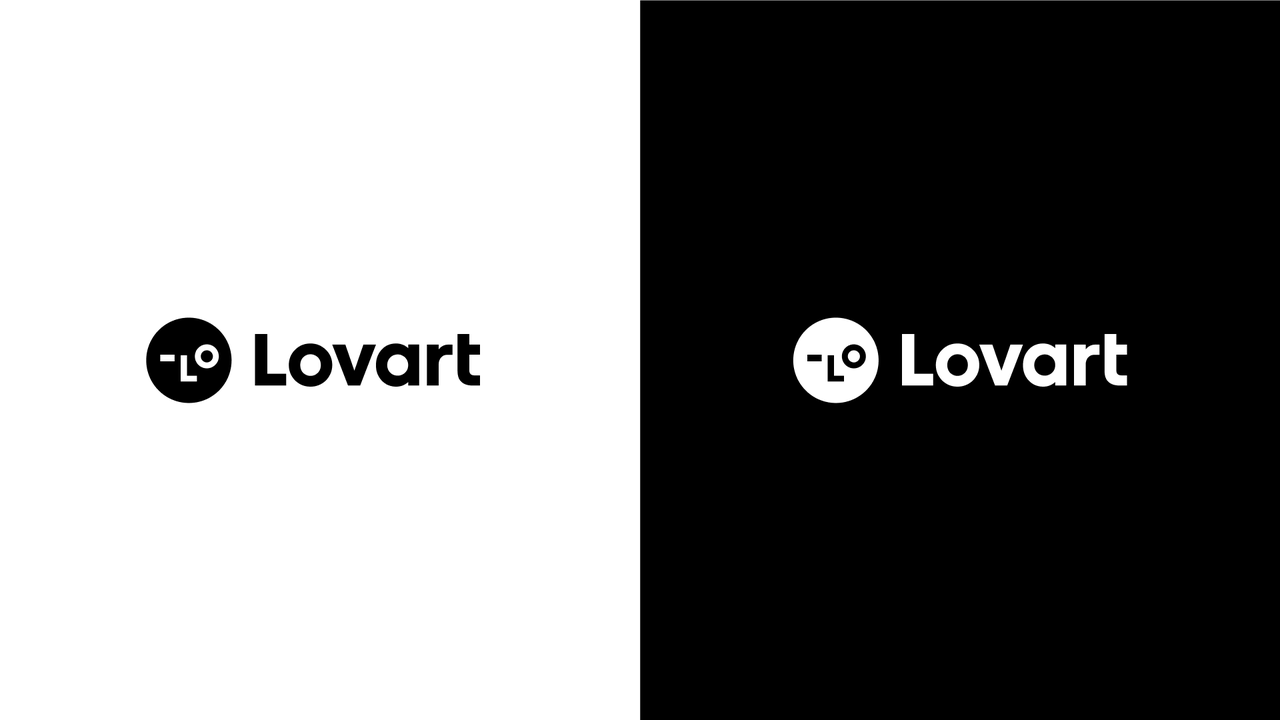}\par}
\vspace{2.5pt}
\hrule height 0.55pt
\vspace{17pt}

\begin{tcolorbox}[colback=white,colframe=frameblue,boxrule=0.45pt,arc=5pt,
  boxsep=0pt,left=21bp,right=21bp,top=17bp,bottom=16bp,before skip=0pt,after skip=3pt]
  {\sffamily\bfseries\fontsize{17}{20}\selectfont\raggedright\PaperTitle\par}
  \vspace{4pt}
  {\sffamily\small\bfseries\color{accent}\PaperAffiliation\par}
  \vspace{9pt}
  {\color{abstractink}
  \looseness=-1\relax
  In multi-turn video editing, each edited clip becomes the input to the
  next edit. Even when individual edits succeed, brightness loss, visual
  artifacts, and audio distortion can accumulate until the clip is
  unsuitable for delivery. We use separate controls to probe how repeated
  variational autoencoder (VAE) reconstruction, unintended changes
  introduced by diffusion transformers, and lossy media transcoding
  contribute to this degradation. Even with direct latent handover, video
  and audio still drift when the model is instructed to leave the clip
  unchanged. Single-turn evaluations fail to capture this cumulative drift.
  We therefore introduce \textbf{MTVEdit-Bench}, which tracks editing
  success and audio-visual quality across 350 five- and ten-turn chains
  comprising 2,375 annotated edits, with still-image references on selected
  turns. To mitigate model-induced drift, we further propose
  \textbf{MTVEdit}, which trains video editing models on their own
  multi-turn rollouts. On-Policy Masked Distillation guides changes within
  the estimated edit region, while frequency-split supervision and an audio
  loss encourage preservation of the surrounding scene and soundtrack. We
  evaluate MTVEdit against MiniMax-H3 and H3--Pika on 20 five-second local
  visual editing chains from MTVEdit-Bench and all 200 chains from its
  companion set, \mbox{MTVEdit-Bench-H3}. Across both test sets and chain
  lengths, MTVEdit achieves the highest mean final scores for technical
  video quality, frame quality, and audio production quality. Compared with
  H3--Pika, it better preserves all three from the first edit to the last,
  with a trade-off in average editing success. The quality advantage persists
  even on chains where both models pass every turn.\par}
  \vspace{14pt}
  {\fontsize{9}{12}\selectfont\raggedright
  \hypersetup{urlcolor=resourcelink}%
  \begin{tabular}[t]{@{}l@{\hspace{1em}}l@{}}
    \ResourceLabel{Date} & Dec, 2026\\
    \ResourceLabel{Project Page} & \href{https://mtvedit-bench.github.io/}{https://mtvedit-bench.github.io/}
  \end{tabular}\par}
\end{tcolorbox}

\section{Introduction}
Video models increasingly unify generation and editing in a multimodal
framework~\cite{jiang2025vace,seedance2026,minimax2026h3,seedance25release2026,alibaba2026happywan}.
Beyond text, conditioning inputs can include images and video
clips~\cite{alibaba2026wan3,kuaishou2026kling4,sand2026magi2} or
audio~\cite{bfl2026flux31,lightricks2026ltx25}. VBench and AVGen-Bench
assess the quality of generated clips~\cite{huang2024vbench,zhou2026avgenbench},
while VEFX-Bench evaluates whether individual edits follow their
instructions~\cite{gao2026vefx}. In production, a clip often undergoes several
revisions, and the output of each edit becomes the starting point for the next.

Image editing has followed a similar path from generation to iterative
refinement~\cite{ideogram2026}. Seedream~5.5 demonstrates a sequence of
100 edits~\cite{seedream2026}. ACEdit, MT-OPSD, and MT Forcing train on
self-generated editing trajectories to improve
stability~\cite{dorfman2026acedit,zhao2026mtopsd,chen2026mtforcing}.
TailSteer learns corrections late in denoising~\cite{li2026tailsteer}, while
D\'ej\`a-VAE stabilizes reconstruction at inference~\cite{libman2026dejavae}.
MTEdit-Bench tracks both instruction following and visual drift across
turns~\cite{chen2026mtedit}.

Video models already perform reference-guided generation and single-turn
editing well~\cite{seedance2026,kling2025omni}, but their behavior under
repeated revision is less well understood. Consider alternating the text on
a sign between ``MOON'' and ``SUN'' (Figure~\ref{fig:qualitative-trajectories}).
The lettering can be correct at each
turn even as the sign's background darkens, the window frames lose definition,
or the soundtrack becomes distorted. After several revisions, these defects
can make the clip unsuitable for delivery. We probe three potential sources of
cumulative degradation through separate controls for repeated variational
autoencoder (VAE) reconstruction, diffusion transformer (DiT) editing under a
fixed \texttt{keep} instruction, and lossy media transcoding.

Measuring this degradation requires tracking the quality of the clip alongside
the success of each edit. In concurrent work, ChatVE-Bench checks each output
against the goal established by the conversation so far~\cite{zhang2026videobanana}.
We introduce \textbf{MTVEdit-Bench}, which judges each requested change
by comparing the turn's actual input and output. It independently tracks
video and audio quality and reports the fraction of chains in which every
edit succeeds. Its five- and ten-turn chains cover local and global visual
edits, audio-only edits, and mixed edits, with still-image references on
selected turns.

\begin{samepage}
In our controls, video and audio drift under a fixed \texttt{keep} instruction
even when direct latent handover bypasses repeated VAE reconstruction and
MP4 transcoding. This finding motivates us to reduce drift in the editing
model itself. VideoBanana limits regeneration at inference by selecting
earlier clips as starting points~\cite{zhang2026videobanana}. We train
\textbf{MTVEdit} to preserve unedited content as it edits its own outputs.
Since these rollouts generally lack paired ground truth, a teacher uses
the source clip and a compound instruction to supervise the intended
edit~\cite{dorfman2026acedit}. Our \textbf{On-Policy Masked Distillation}
confines the correction to the estimated edit region. Separate losses
encourage the model to preserve coarse appearance and fine detail elsewhere,
along with the input soundtrack.

On the five-second local visual editing subset of MTVEdit-Bench and the
companion test set MTVEdit-Bench-H3, MTVEdit better preserves video and
audio quality across successive turns than its direct baseline, H3--Pika.
We also observe a trade-off between quality preservation and
editing success.

\subsection*{Contributions}
\begin{enumerate}
  \setlength{\itemsep}{0pt}
  \setlength{\parsep}{0pt}
  \item \textbf{Analysis of multi-turn degradation.} We use separate
  controlled tests to examine how VAE reconstruction, DiT editing, and lossy
  transcoding can each introduce cumulative drift.

  \item \textbf{MTVEdit-Bench.} We introduce 350 five- and ten-turn chains
  comprising 2,375 annotated edits. Our protocol measures editing success and
  audio-visual quality at each turn, as well as the fraction of chains in which
  every edit succeeds. For rapid evaluation, we also release
  \textbf{MTVEdit-Bench-H3}, a companion test set of 200 local visual editing
  chains with H3-generated source clips and text-only instructions.

  \item \textbf{MTVEdit.} We develop an on-policy training method that uses
  region-specific supervision to limit unintended changes as a video editing
  model repeatedly edits its own outputs.
\end{enumerate}
\end{samepage}

\section{Related Work}
\subsection{Multi-Turn Editing Methods}
Multi-turn training methods address the drift that arises when an image
editing model repeatedly edits its own outputs.
MT-OPSD generates training inputs by repeatedly asking the student model
to keep the image unchanged. For a subsequent edit, the student uses the
resulting image and the teacher uses the clean source. The student matches
the teacher's predicted flow velocity at sampled steps along its own
denoising trajectory~\cite{zhao2026mtopsd}. ReCAST resamples reference latents
along verified editing trajectories and probes drift with 100 consecutive
no-op edits~\cite{kim2026recast}. In a final stage of training, TailSteer
learns to concentrate preservation corrections in the last denoising
steps~\cite{li2026tailsteer}. MT Forcing~\cite{chen2026mtforcing}
uses a single-turn teacher for distribution matching distillation
(DMD)~\cite{yin2024dmd} and adds teacher forcing on reference trajectories.
They test autoregressive editing with
SenseNova-U1~\cite{diao2026sensenovau1} and SenseNova-U1.5~\cite{diao2026sensenovau15}.
ACEdit uses DMD to align the distribution of the student model's sequential
edits with that of a teacher performing the cumulative edit in a single
turn, given the original image and a compound instruction~\cite{dorfman2026acedit}.
MTVEdit adopts this DMD framework for video. On local forward edits, it confines
distillation to the estimated edit region, preserves coarse appearance
and fine detail outside it, and uses the input soundtrack as the audio target.

Other methods limit unintended changes at inference. FreqEdit
preserves high-frequency features, VAE-LFA aligns low-frequency statistics,
and D\'ej\`a-VAE stabilizes reconstruction~\cite{liao2026freqedit,wang2026vaelfa,libman2026dejavae}.
After decoding, the public Ideogram~4.6 dev pipeline~\cite{ideogram2026}
uses Snapback to restore pixels from the first reference where RGB differences
are small.\footnote{For matching image sizes, the \href{https://github.com/ideogram-oss/ideogram4.6/blob/main/src/ideogram4/pipeline_ideogram4_6.py\#L868-L876}{pipeline} applies \href{https://github.com/ideogram-oss/ideogram4.6/blob/main/src/ideogram4/snapback.py\#L35-L66}{Snapback} with feathered edit boundaries.}
Revelio~\cite{lin2026revelio} predicts a sparse edit map for images and
videos, denoises only the selected tokens, and copies the remaining latents
from the input. MTVEdit uses its edit mask to guide distillation and
preservation losses on the model's own multi-turn video rollouts.
Code as Pixels uses a coding agent to edit pixels and a frozen diffusion
model to denoise the changed region~\cite{du2026codeaspixels}.

VideoBanana limits repeated video regeneration through inference-time
planning~\cite{zhang2026videobanana}. At each turn, its agent reconstructs
the current goal from the conversation and uses verifier scores to choose
the source clip or an earlier output as its starting point. It can combine
outstanding edits into one request or undo an edit by returning a clip
that already meets the goal. MTVEdit trains the editing model to limit
drift when each turn builds on the previous output.

\subsection{Multi-Turn Image Editing Benchmarks}
MagicBrush and MSE-Bench evaluate short editing chains~\cite{zhang2023magicbrush,qu2025vincie}.
LME-Bench evaluates ten-turn sessions. Its SR@\(k\) is the fraction of
sessions that meet both instruction-following and consistency criteria at
every turn through \(k\)~\cite{zhao2026mtopsd}. Our all-turn success rate
(ATSR) uses the same aggregation at the end of a chain, with the
per-turn pass criteria defined in Section~\ref{sec:evaluation-protocol}.
Add \& Preserve measures drift outside a designated edit region~\cite{li2026tailsteer}.
REED-VAE uses an inverse-edit diagnostic to assess fidelity when an edit
and its reversal return to the same target state~\cite{almog2025reedvae}.
MTEdit-Bench distinguishes instruction following, content consistency,
and visual-quality drift, and tests whether a model can use earlier
instructions and image states~\cite{chen2026mtedit}. EdiVal-Agent scores
the requested change, the consistency of untouched objects and background,
and overall image quality separately~\cite{chen2026edival}.
This distinction also matters in video, where a requested change can be
visible even as the video loses detail or the soundtrack becomes distorted.

\subsection{Video Editing Benchmarks}
VBench includes a frame-level measure of visual quality, while AVGen-Bench
evaluates audio production quality~\cite{huang2024vbench,zhou2026avgenbench}.
For video quality assessment, DOVER++ separates technical distortions from
aesthetic preferences~\cite{wu2023dover}.
VEFX-Bench covers individual edits and visual effects, while CoVEBench
and CoinVE-Bench test multiple operations in one
request~\cite{gao2026vefx,wu2026covebench,long2026coinve}. AVENUE and
AVE-Compass evaluate audio-visual edits and content preservation~\cite{kim2026avenue,wen2026avecompass}.
OmniEdit-Bench covers spatial, temporal, audio, and reference-based
edits~\cite{miao2026omniedit}.

For sequential editing, Sora100K reconstructs editing trajectories from
platform records~\cite{yang2026sora100k}, and AVCodeEdit studies revisions
to a persistent code project~\cite{chen2026avcodeedit}. In concurrent work,
ChatVE-Bench tests whether the output reflects the current conversation
goal as users revise, undo, or redo earlier visual edits~\cite{zhang2026videobanana}.
MTVEdit-Bench asks whether each request succeeds on the clip actually
supplied at that turn and how video and audio quality change across turns.

\section{Why Is Multi-Turn Video Editing Hard?}
\subsection{What Counts as Degradation?}
Multi-turn degradation is the progressive loss of editability or
perceptual quality when a model repeatedly edits its own outputs.
\emph{Editability} declines when changes the model can readily make in a
single pass become unreliable in later turns. Instruction difficulty and
failures on prerequisite edits can also affect the observed success rate.
\emph{Perceptual quality} can deteriorate as the video darkens or
flickers, or the soundtrack loses clarity. Suppose the instruction asks
only for new lettering on a sign. Under the full benchmark protocol,
replacing or removing the dialogue fails the turn even if the lettering is correct. If the same
dialogue remains intelligible but sounds slightly less clear, the edit
can pass while audio quality declines (Section~\ref{sec:evaluation-protocol}).

\subsection{Temporal and Audio-Visual Constraints}
In both image and video editing, each turn must preserve earlier changes
that still apply. Video editing adds two constraints within each turn:
the edit must remain coherent across frames~\cite{geyer2023tokenflow}, and
the soundtrack must stay consistent with the scene. For example, a recolored
subject can look plausible in each frame yet flicker in playback if its color
shifts as it moves or reappears after occlusion. A lighting edit may need to preserve
dialogue and ambience, while changing an on-screen event may require a
synchronized change to its sound~\cite{kim2026avenue}. Each turn starts
from the previous output, so flicker, motion errors, or audio-visual
misalignment can persist and compound across turns.

\subsection{Where Does Degradation Come From?}
\label{sec:degradation-sources}
To trace the sources of audio-visual drift, we hold the intended content
fixed in three controls, extending work that examines the VAE and DiT
separately in image editing~\cite{wang2026vaelfa}.

\emph{VAE reconstruction.} We repeatedly encode and decode video and audio
in memory without editing. Both lose fidelity relative to the source
(Figure~\ref{fig:vae-reconstruction-comparison}).

\emph{DiT editing with latent handover.} A video editing model can change
content that the instruction asks it to preserve~\cite{zhang2026videobanana}.
All models start from the same video and audio latents for each clip.
For ten turns, a fixed \texttt{keep} instruction asks each model to preserve
its current input. We pass latents directly between turns and compare each
decoded output with the decoded starting latents before MP4 export
(Figure~\ref{fig:keep-stability-trajectories}).

\emph{Lossy MP4 transcoding.} We export the source RGB frames as H.264
video in MP4 and feed the decoded RGB frames into the next export. After
ten rounds, frame-aligned PSNR relative to the source depends on both
encoding quality and RGB conversion during readback
(Figure~\ref{fig:mp4-transcoding-psnr}).

Direct latent handover avoids repeated VAE round trips and MP4 transcoding
in the feedback path, yet all three models lose visual and audio fidelity
as they process their own outputs.

\subsection{Exposure Bias and the Supervision Gap}
\label{sec:exposure-bias}
A model trained on clean sources or fixed reference trajectories must
edit its own imperfect outputs at inference. This exposure bias can
amplify drift. Obtaining reliable targets for these inputs is difficult.
For images, MTEdit crops successive edit states from a jointly generated
high-resolution canvas~\cite{chen2026mtedit}. A video target must remain
coherent across frames and with its soundtrack. On ChatVE-Bench, MiniMax-H3
loses visual quality over repeated edits~\cite{zhang2026videobanana}.
Using such outputs as targets risks reproducing their artifacts.

In autoregressive video generation, a recorded clip pairs a real prefix
with its continuation. Self Forcing trains on generated histories to
address exposure bias~\cite{huang2025selfforcing}. In editing, the next
target must be a revision of the clip the student model actually produced.
Even a correct edit can leave details that differ from the annotated
trajectory, so the next annotated target may no longer match that
input~\cite{dorfman2026acedit}.

The lack of a unique target also complicates evaluation. Changing the lettering
on a sign reduces similarity to the source even if the edit is perfect.
We therefore track editing success and audio-visual quality separately.

\section{MTVEdit-Bench}
\label{sec:mtvedit-bench}
MTVEdit-Bench tracks per-turn editing success and audio-visual quality.
Its 350 five- and ten-turn chains cover local and global visual edits,
audio-only edits, and mixed audio-visual edits, with still-image references
on selected turns. We also introduce MTVEdit-Bench-H3, a companion test set
for rapid evaluation of local visual edits. Table~\ref{tab:sequential-benchmarks}
compares both sets with existing image and video editing benchmarks.

\begin{table}[H]
  \centering\small
  \caption{Multi-turn editing datasets. Model names identify generated source media.
    Durations are nominal clip lengths.}
  \label{tab:sequential-benchmarks}
  \newcommand{\publicdata}{\makebox[1.7em]{\checkmark}}
  \setlength{\tabcolsep}{0pt}
  \begin{tabular*}{\linewidth}{@{\extracolsep{\fill}}l l r r l l l c@{}}
    \toprule
    \textbf{Benchmark} & \shortstack[l]{\textbf{Chain}\\\textbf{length}} &
    \textbf{Chains} & \shortstack[r]{\textbf{Total}\\\textbf{turns}} &
    \textbf{Source} & \textbf{Resolution} & \textbf{Duration} & \textbf{Availability} \\
    \midrule
    \multicolumn{8}{@{}l}{\textit{Image editing}} \\[2pt]
    MagicBrush (test)~\cite{zhang2023magicbrush} &
    1--3 & 535 & 1,053 &
    MS COCO photos &
    \(500\!\times\!500\) (most) &
    \textemdash & \href{https://huggingface.co/datasets/osunlp/MagicBrush}{\publicdata} \\
    \addlinespace
    LME-Bench~\cite{zhao2026mtopsd} &
    10 & 100 & 1,000 &
    Z-Image-Turbo & \(1024\!\times\!1024\) &
    \textemdash & \href{https://huggingface.co/datasets/metazlb/LME-Bench}{\publicdata} \\
    \addlinespace
    MTEdit-Bench~\cite{chen2026mtedit} &
    4 or 8 & 250 & 1,400 &
    Third-party images & \textemdash &
    \textemdash & \(\times\) \\
    \midrule
    \multicolumn{8}{@{}l}{\textit{Video editing}} \\[2pt]
    Sora100K~\cite{yang2026sora100k} &
    2--39 & 8,024 & 33,799 &
    Sora & \textemdash & \textemdash & \(\times\) \\
    \addlinespace
    ChatVE-Bench~\cite{zhang2026videobanana} &
    5--8 & 144 & 907 &
    VEFX-Bench~\cite{gao2026vefx} & \(\sim\)720p & \(\sim\)2\,s &
    \href{https://huggingface.co/datasets/JiayiZhang14/ChatVE-Bench}{\publicdata} \\
    \addlinespace
    \textbf{MTVEdit-Bench} &
    5 or 10 & 350 & 2,375 &
    Seedance 2.5 & 1080p & 5, 10 or 15\,s &
    \href{https://huggingface.co/datasets/lovartai/MTVEdit-Bench}{\publicdata} \\
    \addlinespace
    \textbf{MTVEdit-Bench-H3} &
    5 or 10 & 200 & 1,425 &
    MiniMax-H3 & \(1344\!\times\!768\) & 5\,s &
    \href{https://huggingface.co/datasets/lovartai/MTVEdit-Bench-H3}{\publicdata} \\
    \bottomrule
  \end{tabular*}\par\vspace{2pt}
  \begin{minipage}{\linewidth}
    \footnotesize\raggedright
    An em dash (\textemdash) indicates an unreported or inapplicable value.
    Availability covers source media and edit instructions.
    Sora100K provides \href{https://huggingface.co/datasets/ysicong/Sora100K}{trajectory metadata} without source videos. We count each transition between videos as one turn.
  \end{minipage}
\end{table}

\subsection{Source Videos}
MTVEdit-Bench source clips were generated with Seedance 2.5~\cite{seedance25release2026}.
We manually screened the generated clips and excluded those with clear
quality issues, such as physically implausible motion.
The retained clips span one to three shots and nominal durations of 5, 10, or 15
seconds, with original frame counts of 121, 241, or 361, respectively.
They include landscape (16:9) and portrait (9:16) formats. Source metadata
record the prompt or description, clip properties, and speech annotations
for English speech, Chinese speech, or no annotated speech.

The released MP4 files contain 1080p HEVC video at 24\,fps and 32\,kHz
stereo AAC audio.

\subsection{Multi-Turn Edit Chain Construction}
Each released chain pairs a source video with a sequence of five or ten edit
instructions. Each turn specifies one observable change, its operation
type, and any reference image. The model under evaluation generates the
intermediate clips, using its own output as the input to the next turn.
We assembled local, global, and audio-containing chains from per-clip edit
plans and drafted mixed visual chains by prompting a multimodal model with
the source video, its soundtrack, and the required number of turns.

A multimodal model audited all 350 draft chains (2,375 turns) against
the source clips, soundtracks, and any reference images. It checked target
visibility or audibility, timing, and feasibility given earlier edits.
Automated checks verified turn order, operation labels, and reference
bindings and flagged out-of-range timestamps and inconsistent loop states.
Candidate revisions went to human reviewers for approval before release.

\paragraph{Forward chains.}
Each turn introduces a new goal (\(A\to B\to C\to D\)), testing whether
the model can build on an earlier edit or shift to a different target.
The five forward types cover local visual edits (\texttt{local\_forward}),
global visual edits (\texttt{global\_forward}), combined local and global
visual edits (\texttt{mixed\_forward}), audio-only edits (\texttt{audio\_forward}),
and combined visual and audio edits (\texttt{av\_mixed\_forward}).

\paragraph{Loop chains.}
Local visual loops (\texttt{local\_loop}) and global visual loops
(\texttt{global\_loop}) test whether the model can repeatedly switch one
target between two states (\(A\to B\to A\to B\)). Both states can differ
from the original.

\begin{figure}[H]
  \centering
  \definecolor{chainsource}{HTML}{6E7789}
  \definecolor{chainlocal}{HTML}{3676A8}
  \definecolor{chainglobal}{HTML}{387E6F}
  \definecolor{chainaudio}{HTML}{AB6826}
  \definecolor{chainstatea}{HTML}{76539F}
  \definecolor{chainstateb}{HTML}{A94468}
  \begin{tikzpicture}[
    x=1mm, y=1mm,
    font=\sffamily\small, text=abstractink,
    clip box/.style={draw=#1, fill=#1!10, rounded corners=1mm,
      minimum width=19mm, minimum height=10mm, align=center,
      inner sep=1mm, line width=0.55pt},
    image tag/.style={draw=abstractink!45, fill=abstractink!4,
      rounded corners=0.65mm, minimum height=4.5mm, inner xsep=1.5mm,
      inner ysep=0pt, font=\sffamily\footnotesize},
    video flow/.style={-{Stealth[length=1.6mm,width=1.25mm]},
      draw=abstractink!80, line width=0.6pt},
    image input/.style={-{Stealth[length=1.4mm,width=1.1mm]},
      draw=abstractink!65, densely dashed, line width=0.55pt},
  ]
    \path[use as bounding box] (0,-9) rectangle (165,45);
    \foreach \turn/\column in {1/53,2/78,3/103,4/128,5/153} {
      \node[font=\sffamily\small\bfseries] at (\column,43) {Turn~\turn};
    }
    \node[anchor=west,font=\sffamily\small\bfseries] at (0,33) {Forward};
    \node[anchor=west,font=\sffamily\small\bfseries] at (0,13) {Loop};
    \node[clip box=chainsource] (forward0) at (28,33) {Source clip};
    \node[clip box=chainsource] (loop0) at (28,13) {Source clip};

    \node[clip box=chainlocal] (forward1) at (53,33) {Replace\\object};
    \node[clip box=chainglobal] (forward2) at (78,33) {Change\\style};
    \node[clip box=chainaudio] (forward3) at (103,33) {Add\\sound effect};
    \node[clip box=chainlocal] (forward4) at (128,33) {Move\\object};
    \node[clip box=chainaudio] (forward5) at (153,33) {Change\\music};
    \foreach \turn/\column/\tone/\state in {
      1/53/chainstatea/{Pop-art comic},2/78/chainstateb/{Live action},
      3/103/chainstatea/{Pop-art comic},4/128/chainstateb/{Live action},
      5/153/chainstatea/{Pop-art comic}
    } {
      \node[clip box=\tone,text=\tone,text width=17mm,font=\sffamily\small\bfseries]
        (loop\turn) at (\column,13) {\state};
    }

    \foreach \fromturn/\toturn in {0/1,1/2,2/3,3/4,4/5} {
      \draw[video flow] (forward\fromturn.east) -- (forward\toturn.west);
      \draw[video flow] (loop\fromturn.east) -- (loop\toturn.west);
    }
    \node[image tag] (forwardimage) at (53,22) {Image X};
    \draw[image input] (forwardimage.north) -- (forward1.south);
    \foreach \turn/\column in {1/53,3/103,5/153} {
      \node[image tag] (loopimage\turn) at (\column,2) {Style reference};
      \draw[image input] (loopimage\turn.north) -- (loop\turn.south);
    }

    \foreach \column/\tone/\legendlabel in {
      25/chainlocal/{Local visual},59/chainglobal/{Global visual},94/chainaudio/Audio
    } {
      \draw[draw=\tone,fill=\tone!10,rounded corners=0.4mm]
        (\column,-7.5) rectangle ++(3,3);
      \node[anchor=west,inner sep=0pt,font=\sffamily\footnotesize]
        at ({\column+4.5},-6) {\legendlabel};
    }
    \draw[image input] (118,-6) -- (125,-6);
    \node[anchor=west,inner sep=0pt,font=\sffamily\footnotesize]
      at (127,-6) {Still-image reference};
  \end{tikzpicture}
  \caption{Schematic examples of five-turn forward and loop editing chains.
    Solid arrows pass the source clip into the first turn and each edited
    output into the next. Colors distinguish local visual, global visual,
    and audio edits in the forward chain. The loop (sample \texttt{000223})
    alternates between a pop-art comic style and a live-action look.
    Dashed arrows mark still-image inputs. Turns 1, 3, and 5 of the loop
    reuse the same style reference.}
  \label{fig:chain-construction}
\end{figure}
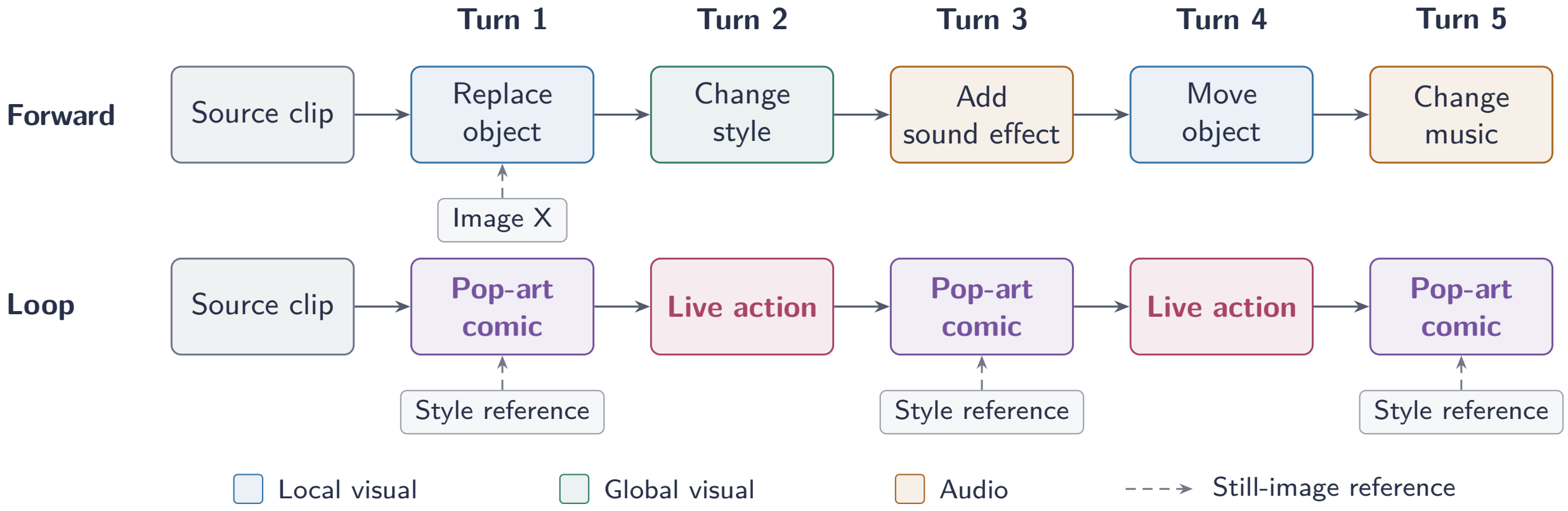

Reference availability defines a separate grouping from the forward and loop
chain types. Instruction-based chains use only text instructions. A
reference-based chain has at least one turn that pairs its text instruction
with a single still image.
The token \texttt{<Picture 1>} refers to the image attached to that turn.
Other turns use the text instruction and the input video. The same image
can be attached again on later turns. Figure~\ref{fig:chain-construction}
illustrates forward and loop chains and how images are attached to individual
turns.

\subsection{Dataset Statistics}
MTVEdit-Bench contains 350 distinct source videos, each paired with one
edit chain, for a total of 2,375 turns. The 191 landscape and 159 portrait
videos span three nominal durations, with 115 five-second clips, 139
ten-second clips, and 96 fifteen-second clips.

\paragraph{Subsets by Reference Availability.}
Reference images appear in 52 of 350 chains (14.9\%) and are used in
100 of 2,375 edit turns (4.2\%). Each reference-based chain has one to
three reference-guided turns. Table~\ref{tab:benchmark-subsets} gives
the counts by subset.

\begin{table}[H]
  \centering\small
  \caption{Chain, turn, and reference image counts by subset.
    The unique image count accounts for references reused across turns.}
  \label{tab:benchmark-subsets}
  \begin{tabular*}{\linewidth}{@{}l@{\extracolsep{\fill}}rrrrr@{}}
    \toprule
    Subset & Chains & Edit turns & \shortstack[r]{Text-only\\turns}
      & \shortstack[r]{Reference-guided\\turns} & \shortstack[r]{Unique reference\\images} \\
    \midrule
    Instruction-based & 298 & 2,005 & 2,005 & 0 & 0 \\
    Reference-based & 52 & 370 & 270 & 100 & 90 \\
    \midrule
    Total & 350 & 2,375 & 2,275 & 100 & 90 \\
    \bottomrule
  \end{tabular*}
\end{table}

\begin{figure}[H]
  \centering
  \includegraphics[width=\linewidth]{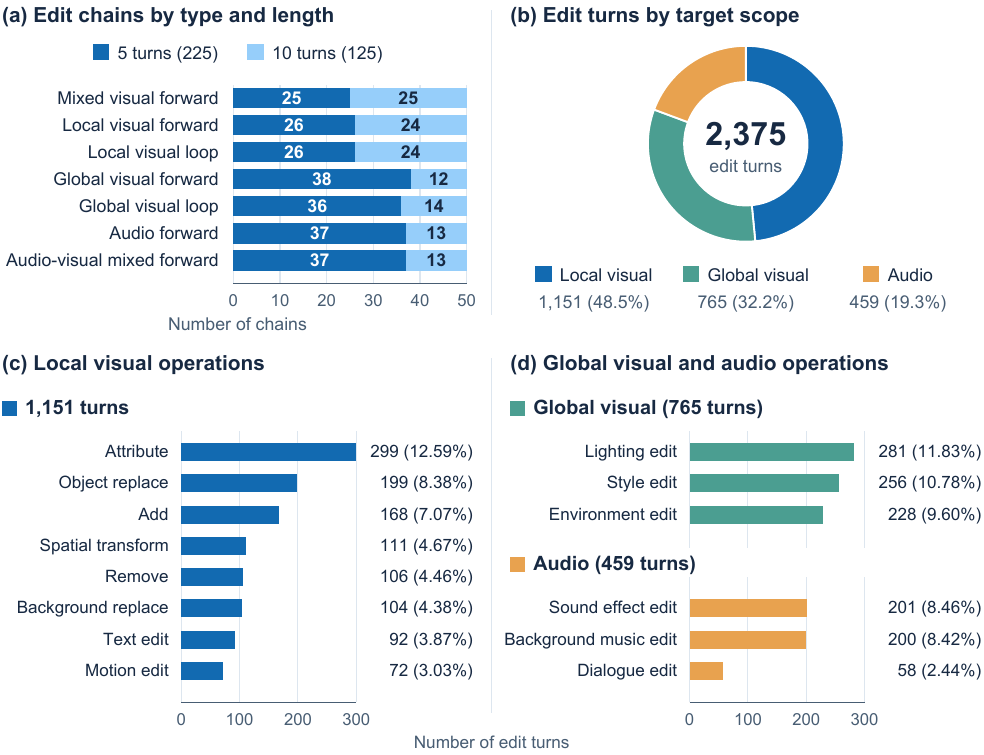}
  \caption{Distribution of edit chains and edit turns in MTVEdit-Bench.
    (a) Five- and ten-turn chain counts by chain type, out of 350
    chains. (b) Turn counts and shares by edit scope. (c) Frequencies
    of local visual operations. (d) Frequencies of global visual and
    audio operations. Counts and percentages in (b)--(d) are calculated
    over all 2,375 edit turns. Panels (c) and (d) use the same horizontal
    count scale.}
  \label{fig:benchmark-distribution}
\end{figure}

\paragraph{Chain and Operation Distributions.}
Figure~\ref{fig:benchmark-distribution}(a) shows that each of the seven
chain types contains 50 chains, for a total of 225 five-turn and 125
ten-turn chains. Local visual, global visual, and audio edits account
for 48.5\%, 32.2\%, and 19.3\% of all turns, respectively
(Figure~\ref{fig:benchmark-distribution}(b)).
Panels (c) and (d) of Figure~\ref{fig:benchmark-distribution} group the
14 operation types by edit scope.

\begin{samepage}
\subsection{Evaluation Protocol}
\label{sec:evaluation-protocol}
An edit can satisfy its instruction even as the video or audio deteriorates.
We evaluate editing success and audio-visual quality separately on the
same saved MP4s. Direct comparisons with the source can penalize intended
changes to the video or soundtrack. We therefore use reference-free
quality metrics that score each output independently, without requiring
a ground-truth edit or an edit mask.

Section~\ref{sec:quantitative-evaluation} evaluates all 20 five-second local
visual editing chains from MTVEdit-Bench and all 200 chains from
MTVEdit-Bench-H3 (Section~\ref{sec:benchmark-h3}). Both evaluations use
the local visual criterion below. Under the full benchmark protocol,
requested visual changes must be visible, requested audio changes must
be audible, and unrelated visual and audio content must be preserved.
We group results by
benchmark and chain length \(T\in\{5,10\}\). Scoring covers the original
source duration. For the MTVEdit-Bench subset, we use the first 121 frames
and \(121/24\) seconds of audio, excluding the three frames added for H3
inference. For MTVEdit-Bench-H3, we use all 124 native frames and the
corresponding audio.\par
\end{samepage}

\paragraph{Per-turn editing success.}
Like CoinVE-Bench~\cite{long2026coinve} and ChatVE-Bench~\cite{zhang2026videobanana},
we use a vision-language model to judge edits. For local visual edits, we ask
\href{https://docs.cloud.google.com/gemini/platform/models/gemini/4-carbon}{\texttt{gemini-4-carbon}}
at temperature~0 for a binary verdict on each turn.
We send the complete input and output MP4s, the original instruction,
and any reference image for that turn. The prompt specifies the target
interval, which defaults to the full scoring window. The input is the
processed source at turn~1 and the previous output thereafter, even if
the previous edit failed. We resubmit requests that yield invalid responses.

Under the local visual criterion, the judge returns \texttt{success} only
when the requested change is clearly visible on the correct target and
meets all explicit constraints.
It returns \texttt{fail} for an unchanged output, a partial edit, or a cut
that merely hides the target. Unrelated changes
affect the verdict only if they violate an explicit constraint or prevent
verification of the requested edit.

An independent edit can pass after an earlier failure, while an edit
blocked by a missing prerequisite fails. Missing or unreadable outputs,
missing required streams, and all remaining turns after an interruption
count as failures. Both instruction difficulty and earlier failures can
therefore affect per-turn success rates.

\paragraph{Average, final, and all-turn success.}
For \(N_T\) scheduled chains of length \(T\), let \(G_{it}=1\) if chain
\(i\) passes turn \(t\) and 0 otherwise. Average success is the percentage
of all \(N_T \times T\) scheduled edits that pass. Final success is
\(\mathrm{Success}_T\). The same average can hide whether failures cluster
in a few chains or affect many. We therefore report the all-turn success
rate (ATSR), the percentage of chains that pass every turn, following
LME-Bench's SR@\(k\)~\cite{zhao2026mtopsd} at \(k=T\).
\[
  \mathrm{Success}_t = \frac{100}{N_T}\sum_{i=1}^{N_T} G_{it},\qquad
  \mathrm{Avg.\ Success} = \frac{1}{T}\sum_{t=1}^{T} \mathrm{Success}_t,\qquad
  \mathrm{ATSR}@T = \frac{100}{N_T}\sum_{i=1}^{N_T}\prod_{t=1}^{T} G_{it}.
\]

\paragraph{Technical quality (TQ).}
Following VideoBanana and CoVEBench~\cite{zhang2026videobanana,wu2026covebench},
we assess visual quality at two scales. TQ uses the technical branch of
DOVER++~\cite{wu2023dover} to detect blur and compression artifacts in
spatiotemporal patches, while VQR rates the overall appearance of
individual frames. For the 121- and 124-frame scoring windows used here,
we sample three 32-frame clips starting at zero-based indices \(0,d,2d\),
where \(d=\lfloor F/3\rfloor\) and \(F\) is the number of valid frames.
We use a stride of two and wrap indices at the end of the window.
In each clip, the sampler takes one \(32\times32\) patch per
cell of a \(7\times7\) grid, keeping patch locations fixed across frames.
We average the raw predictions over all spatiotemporal locations and
clips to obtain \(s\). We apply the \href{https://github.com/VQAssessment/DOVER/blob/master/evaluate_a_set_of_videos.py#L24-L33}{official conversion}
and \href{https://github.com/VQAssessment/DOVER/blob/master/evaluate_a_set_of_videos.py#L128-L134}{scale the result to 0--100},
giving \(\mathrm{TQ}=100\,\sigma((s-0.1107)/0.07355)\),
where \(\sigma\) is the logistic sigmoid.

\paragraph{Frame quality (VQR).}
We sample ten evenly spaced frames, including both endpoints of the
scoring window, and encode each as a JPEG at quality~95. We use the
official \href{https://huggingface.co/TianheWu/VisualQuality-R1-7B#non-thinking-inference}{Non-Thinking prompt} for \mbox{VisualQuality-R1-7B}~\cite{wu2025visualquality}
to request an independent rating on a 1--5 scale for each frame.
VQR averages the ten raw ratings without clipping and does not measure
temporal consistency.

\newpage
\paragraph{Audio production quality (PQ).}
Following AVGen-Bench~\cite{zhou2026avgenbench}, we use Meta Audiobox
Aesthetics~\cite{tjandra2025audiobox} to rate audio production quality on
a 1--10 scale. PQ reflects clarity, distortion, and dynamics across speech,
music, and sound effects. The predictor converts audio to 16\,kHz mono
and averages scores from non-overlapping ten-second windows, weighted by
valid audio duration. Each clip in our local evaluations fits in one window.

\paragraph{Quality changes and coverage.}
Higher scores indicate better quality for all three metrics. Within each
chain, we fix the TQ spatial sampling seed and the VQR generation seed
across models and turns. Each source provides a shared turn~0 baseline
in Figure~\ref{fig:benchmark-trajectories}. We compute per-turn means over
chains scorable for all three models, regardless of edit success. Coverage
is the fraction of eligible chains contributing to each mean. For PQ, we
exclude intentionally silent clips.

Table~\ref{tab:editing-results} reports the mean within-chain change
\(\Delta Q=Q_T-Q_1\) from the first edit to the last, using chains scorable
for all three models at both endpoints. We use the first edited output
as the reference to distinguish quality changes over successive edits
from the initial quality change introduced by a single edit.
Table~\ref{tab:joint-success-quality}
restricts the comparison to chains on which H3--Pika and MTVEdit both
passed every turn. Since requested edits can themselves affect quality,
we also measure drift from turn~0 under a fixed \texttt{keep} instruction
(Section~\ref{sec:keep-stability}).

\subsection{MTVEdit-Bench-H3}
\label{sec:benchmark-h3}
We constructed MTVEdit-Bench-H3 as a separate test set for rapid evaluation
of editing success and audio-visual quality over successive local visual edits.
Each of its 200 chains starts from a clip generated with
MiniMax-H3. All clips share the same format of 124 frames at
\(1344\times768\) pixels. The 1,425 instructions specify edits through
text alone, without reference images. We chose simple changes that
MiniMax-H3 can typically perform in a single turn to limit the influence
of instruction difficulty on the evaluation.

The set contains 147 local forward chains and 53 local loops. Of these,
115 have five turns and 85 have ten. We apply the local visual criterion
in Section~\ref{sec:evaluation-protocol} and report per-turn editing success,
TQ, VQR, and PQ, along with ATSR@5 and ATSR@10.

\begin{figure}[H]
  \centering
  \input{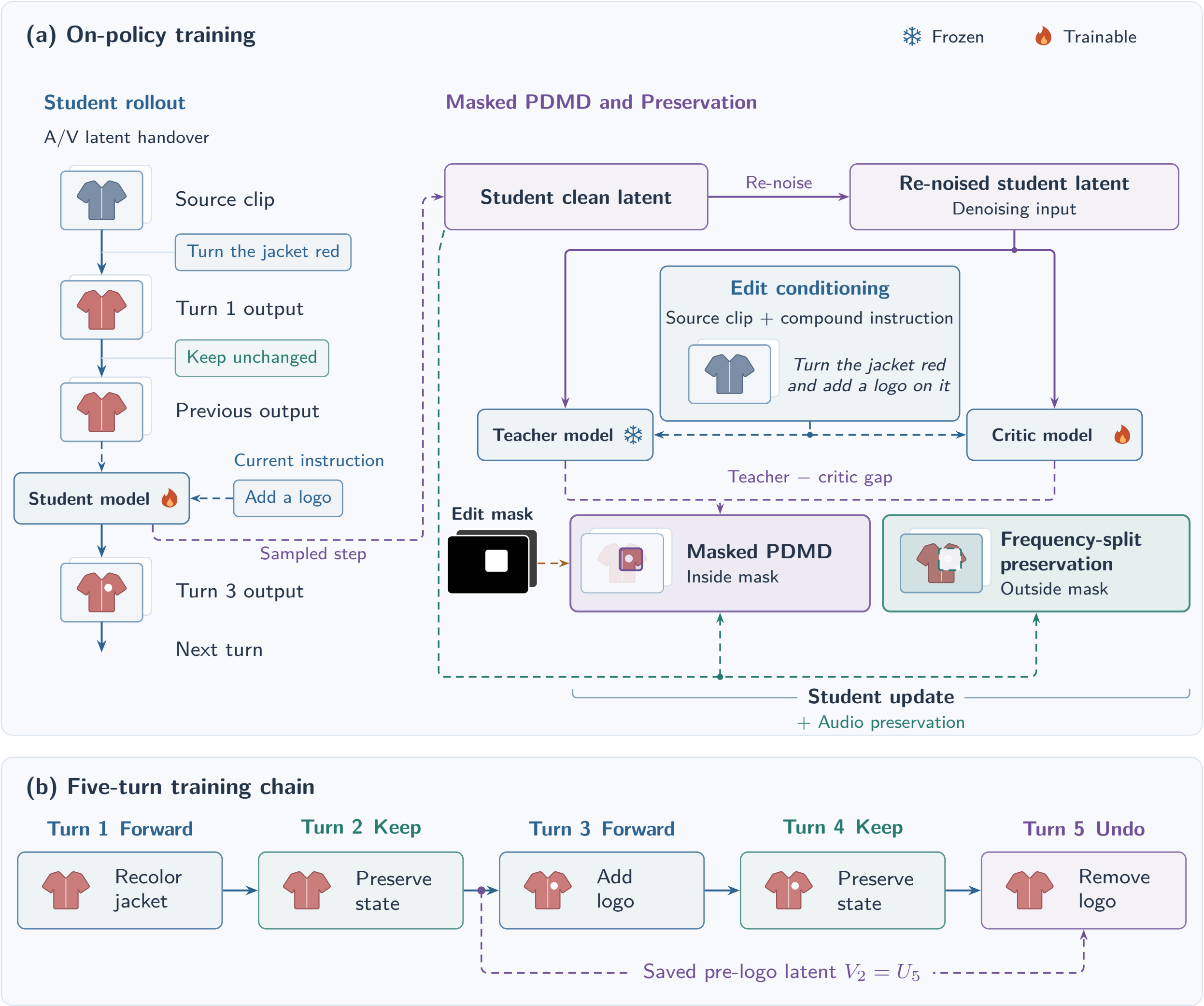}
  \caption{MTVEdit training overview. (a) The student adds a logo to the
    turn-2 output. The teacher and critic share the source clip and compound
    instruction (dashed blue) and denoise the same re-noised student latents
    (solid purple). Masked PDMD uses their clean video prediction gap to
    correct the student prediction inside the mask and form a detached target.
    Frequency-split preservation acts outside the mask, and audio preservation
    uses the input track. The critic learns by video flow matching on detached
    samples from a fresh student rollout. (b) The chain recolors a jacket,
    adds a logo, and removes it. Turn~5 edits the turn-4 output and uses the
    pre-logo video latent from turn~2 as its undo reference (\(V_2=U_5\)).
    This reference guides the edit mask and coarse appearance in the restored region.}
  \label{fig:mtvedit-training}
\end{figure}

\begin{samepage}
\section{Method}
\label{sec:method}
\subsection{MTVEdit Overview}
MTVEdit-Bench measures two objectives that can compete. A model that
copies its input preserves quality but fails any request for a change.
MTVEdit aims to reduce the drift observed with direct latent handover
(Section~\ref{sec:degradation-sources}) while keeping the model responsive
to local edits. We train the student model on its own rollouts to expose
it to the inputs it encounters at inference. Since these rollouts generally
lack paired ground truth (Section~\ref{sec:exposure-bias}), we follow
ACEdit~\cite{dorfman2026acedit} and use distribution matching distillation
(DMD)~\cite{yin2024dmd}. Turn~3 in
Figure~\ref{fig:mtvedit-training}(a) illustrates the asymmetric conditioning.
The student receives the previous output, in which the jacket is already
red, and the instruction to add a logo. The frozen teacher and trainable
critic receive the original clip and a compound instruction to turn the
jacket red and add the logo. The critic learns the rollout distribution
by denoising samples from the student.

The model must add the logo while preserving the jacket's red color.
Penalizing all changes to the jacket could suppress the logo, while
applying the distillation correction to the entire jacket could alter
its color. MTVEdit therefore uses \emph{masked projected DMD} (Masked PDMD)
to restrict the teacher--critic correction to the estimated spatiotemporal
edit region.
Outside that region, \emph{frequency-split preservation} anchors coarse
appearance to a running reference and fine detail to the current input.
A separate audio loss preserves the input soundtrack during visual edits.

\end{samepage}

\subsection{Training Chain Construction}
\label{sec:training-chains}
Each training trace pairs a source clip with three ordered local visual
edits (Forward or Undo). We insert two Keep turns at random
positions to form a five-turn rollout, preserving the original edit order.
In Figure~\ref{fig:mtvedit-training}(b), the three edits recolor the
jacket, add a logo, and remove it. Turns~2 and~4 are Keep turns.

The teacher must apply all active edits to the source clip in one pass,
so successive Forward edits make its compound instruction harder to
execute. Keep turns and edit--undo cycles extend the rollout while
limiting the number of active edits. They also supply known states to
preserve or restore on turns where DMD alone offers only
distribution-level supervision.

\textbf{Forward.} The instruction introduces a new change while earlier
edits remain in effect, as when the student adds a logo to the red jacket.

\begin{samepage}
\textbf{Keep.} A \texttt{keep} instruction asks the student to return the current
state unchanged. This trains the preservation behavior needed for
idempotence when an instruction is already satisfied.

\end{samepage}

\textbf{Undo.} Each undo in the cached traces reverses the preceding
non-undo edit with the same scope. If that edit occurred at turn \(s\),
we save its input video latent
\(U_t=V_{s-1}\) as the reference for the undo at turn \(t\). Inserted Keep
turns leave this pairing intact. The undo constrains the coarse appearance
of the restored region to that reference, supporting cycle consistency.

\subsection{On-Policy Masked Distillation}
\label{sec:on-policy-masked-distillation}

\paragraph{Self-Generated Rollouts.}
Each rollout starts from the source video and audio latents \((V_0,A_0)\).
On each subsequent turn \(t\), the student model conditions on the current
instruction and its own previous output \((V_{t-1},A_{t-1})\). This on-policy rollout
exposes the student model to its own accumulated errors during training.

At each turn, the student denoises a separate latent \(z\) initialized
with Gaussian noise. At noise level \(\sigma\), it uses the predicted
velocity \(v\) to estimate the clean latent as \(z+\sigma v\).
Between steps, the sampler adds fresh Gaussian noise at
the next modality-specific level. On local Forward turns, first-step
predictions determine the edit mask. We sample one denoising step uniformly
per rollout~\cite{dorfman2026acedit}. Each turn's student loss uses its clean
predictions \((\widehat V_t,\widehat A_t)\) at this shared step. We pass the
final latents \((V_t,A_t)\) to the next turn, stopping gradients at handover.

\paragraph{DMD Supervision.}
The frozen teacher models the target distribution, and the critic models
the student's rollout distribution. Both are conditioned on the source
clip and the compound instruction (Figure~\ref{fig:mtvedit-training}(a)).
On Forward and Undo turns, we re-noise a detached copy of the sampled
student latents \((\widehat V_t,\widehat A_t)\) at video and audio noise levels
derived from a shared random draw. Both models denoise this same latent pair.
The teacher's clean video prediction minus the critic's,
\(\widehat V_t^{\mathrm T}-\widehat V_t^{\mathrm C}\), gives the direction
of the distillation correction. We project and normalize this direction,
then add it to the student's clean video prediction only inside the mask.
Outside the mask, the target equals the prediction and the distillation error is zero.

\paragraph{Masked PDMD.}
The few-step model's first clean video estimate (\(x_0\)) already reveals
likely edit locations. For local Forward edits, we threshold its mean
absolute difference from the input latent at each video token. We take
the tokenwise maximum of the masks from the student and its frozen initialization to
cover changes the student misses. Undo compares the input with the saved
pre-edit state \(U_t\). Keep uses a zero mask. The code supports a full
mask for global edits, which we exclude from training.

On Forward turns, PDMD acts inside the mask and both coarse and detail
preservation act outside it. Keep turns skip PDMD and preserve both
across the full video latent. Undo turns also apply PDMD inside the
mask and preserve fine detail outside it. Coarse preservation covers
the full latent on Undo turns. Inside the mask at turn~5 in
Figure~\ref{fig:mtvedit-training}(b), the saved pre-logo jacket supplies
the target for restoring the red color beneath the logo.

The spatiotemporal mask \(m=m_t\) assigns each video token a weight in
\([0,1]\), broadcast across its channels. Let
\(g=\widehat V_t^{\mathrm T}-\widehat V_t^{\mathrm C}\) be the teacher--critic
gap and \(r=\widehat V_t-\widehat V_t^{\mathrm C}\) the student--critic
residual. Following projected DMD (PDMD)~\cite{wang2026pdmd}, we remove
the component of \(g\) parallel to \(r\). In MTVEdit, we weight the projection
by \(m\) and normalize the correction by the masked mean absolute difference
between the student and teacher predictions.
\[
  \Delta_t =
    \frac{1}{s_t}\left(g-\frac{\langle g,r\rangle_m}
      {\langle r,r\rangle_m+\epsilon}\,r\right),
  \qquad
  s_t = \max\!\left(10^{-2},
    \frac{\sum_i m_i \lvert\widehat V_{t,i}-\widehat V^{\mathrm T}_{t,i}\rvert}
         {\max(\sum_i m_i,\epsilon)}\right).
\]
Here \(\langle a,b\rangle_m=\sum_i m_i a_i b_i\) sums over all scalar
entries of the clip's video latent, and \(\epsilon=10^{-8}\).

In the regression target, \(\odot\) denotes elementwise multiplication.
\begin{align}
  V_t^{\mathrm{target}} &= \operatorname{sg}\!\left(\widehat V_t+m_t\odot\Delta_t\right),
  \label{eq:mtvedit-pdmd-target} \\
  \mathcal L_{\mathrm{PDMD},t} &=
    \operatorname{MSE}\!\left(\widehat V_t,V_t^{\mathrm{target}}\right).
  \label{eq:mtvedit-pdmd}
\end{align}
Here \(\operatorname{sg}\) denotes stop-gradient. The MSE averages over the
full video latent tensor, including entries with zero error where \(m_t=0\).

\paragraph{Frequency-Split Preservation.}
When adding the logo in Figure~\ref{fig:mtvedit-training}(a), the model
should preserve the scene's lighting and the jacket's fabric texture outside
the logo region. For lighting and color, we use a running reference that
starts at the source latent \(V_0\) and updates only within edit masks. This
gives unchanged regions a stable target even if the latest output has
already drifted. For fine detail, we use the current input \(V_{t-1}\), which
contains the latest edges and textures, including those from earlier edits.

Let \(X\) be an unpacked video latent with shape \(C\times F\times H\times W\),
where \(C\) counts channels, \(F\) counts latent frames, and \(H\times W\) is
the spatial size. Within each frame and channel, \(B(X)\) fills every position
in each spatial block with its mean, yielding the coarse component. The
residual \(D(X)=X-B(X)\) captures fine detail. Both components retain the
\(C\times F\times H\times W\) shape of \(X\).

On Forward turns, we update the reference inside the mask using the final
output. On Undo turns, we blend in the saved pre-edit state \(U_t\) inside the
mask and use the result as both the current coarse target and the next
reference. Keep turns leave the reference fixed.
\begin{center}
  \small
  \begin{tabular}{@{}lll@{}}
    \toprule
    Turn & Coarse target \(R_t\) & Coarse weight \(w_t\) \\
    \midrule
    Forward & Running reference before the turn & \(1-m_t\) \\
    Keep & Unchanged running reference & \(1\) \\
    Undo & Running reference after blending in \(U_t\) & \(1\) \\
    \bottomrule
  \end{tabular}
\end{center}
In \(\operatorname{MSE}_w\), we weight each squared error by \(w\) and average
over the full latent tensor.
\begin{equation}
  \mathcal L_{\mathrm{pres},t} =
  \underbrace{\operatorname{MSE}_{w_t}\!\left(B(\widehat V_t), B(R_t)\right)}
    _{\text{Coarse Preservation Loss}}
  + \underbrace{\operatorname{MSE}_{1-m_t}\!\left(D(\widehat V_t), D(V_{t-1})\right)}
    _{\text{Detail Preservation Loss}}.
  \label{eq:mtvedit-preservation}
\end{equation}
The coarse and detail terms use per-position weights \(w_t\) and \(1-m_t\),
respectively, with both terms applied outside the edit mask on Forward turns
and the coarse term applied to the full latent on Keep and Undo turns.
The two terms sum to the video preservation loss \(\mathcal L_{\mathrm{pres},t}\).
The student objective in Eq.~\eqref{eq:mtvedit-student} applies a single
coefficient \(\lambda_{\mathrm{pres}}\) to their sum.

\paragraph{Training Objective and Updates.}
We average the weighted objective over the \(N\) turns in the rollout.
\begin{equation}
  \mathcal L_{\mathrm{student}} = \frac{1}{N}\sum_{t=1}^{N}\left(
    \mathcal L_{\mathrm{PDMD},t}
    + \lambda_{\mathrm{pres}}\mathcal L_{\mathrm{pres},t}
    + \lambda_{\mathrm{aud}}\mathcal L_{\mathrm{aud},t}\right).
  \label{eq:mtvedit-student}
\end{equation}
The two video terms shown in Figure~\ref{fig:mtvedit-training}(a) are the
Masked PDMD loss in Eq.~\eqref{eq:mtvedit-pdmd} and the frequency-split
preservation loss in Eq.~\eqref{eq:mtvedit-preservation}.

\textbf{Audio preservation} (\(\mathcal L_{\mathrm{aud},t}\)).
Because the training chains contain only visual edits, this loss uses the
current input soundtrack as a target to preserve it during editing.
We compute the latent MSE between the sampled audio prediction
\(\widehat A_t\) and the current audio input \(A_{t-1}\) over their shared
time span in each stereo channel.

We warm up the critic on detached estimates sampled across denoising steps
of Forward and Undo turns. Its flow-matching target is the clean video
latent minus the sampled noise under our velocity convention. After each
student update, we rerun the same chain without gradients and use the
fresh estimates to train the critic.

\section{Experiments}

\subsection{Experimental Setup}
\label{sec:experimental-configuration}
\paragraph{Models and Training.}
H3--Pika uses the MiniMax-H3 backbone~\cite{minimax2026h3} with the
Pika H3 Flex adapter for reference-to-video-and-audio (Ref2VA)
generation~\cite{pikalabs2026h3flex}. We initialize the MTVEdit student
model from H3--Pika and train a rank-32 LoRA~\cite{hu2021lora}. The
teacher uses the frozen original H3 backbone, and the critic learns
from student rollouts through a separate rank-64 LoRA on the same backbone.

The training pool contains 1,071 distinct traces from 736 source clips,
including both generated clips and existing footage. Each trace specifies
three local visual edits (Forward or Undo) on a 124-frame, 480p clip.
We insert two Keep turns per trace (Section~\ref{sec:training-chains}).
During the five-turn on-policy rollout, the student model passes its own
video and audio latents to the next turn. We separately cache Qwen3-VL
conditioning embeddings for each instruction paired with the source clip
or an intermediate clip generated offline by H3--Pika.

\paragraph{Evaluation Settings.}
MTVEdit and its direct baseline, frozen H3--Pika, use the same six-step
Pika \href{https://github.com/Pika-Labs/Pika-H3-Flex/blob/f961d7ed09a5932b7533559211b7d233e8f1c8e8/src/pika_h3/core/sampling.py#L3-L24}{\mbox{re-noising sampler}}~\cite{pika2026flex}. The original MiniMax-H3
serves as a reference with 20 Euler steps per edit. All three models
use matched seeds and source clips, the original H3 video and audio
VAEs, and no inference-time masking (Section~\ref{sec:mask-guided-inference}).
They pass video and audio latents directly to the next turn's DiT and
use decoded frames held in memory for visual-language conditioning.

To limit inference cost, we restrict MTVEdit-Bench to its 20 five-second
local visual editing chains (12 five-turn and 8 ten-turn).
At each length, half are \texttt{local\_forward} chains and half are
\texttt{local\_loop} chains. We center-crop and resize each source to
\(1344\times768\) in landscape or
\(768\times1344\) in portrait, then repeat the final frame three times
to pad the 24\,fps clip from 121 to 124 frames before VAE encoding.
On MTVEdit-Bench-H3 (Section~\ref{sec:benchmark-h3}), we use all 200
text-only chains (115 five-turn and 85 ten-turn) at their native
\(1344\times768\) resolution and 124-frame length.

For Figures~\ref{fig:qualitative-trajectories} and \ref{fig:benchmark-trajectories},
all three models use the same local editing template adapted from the
MiniMax-H3 prompt guide.\footnote{\href{https://github.com/MiniMax-AI/MiniMax-H3/blob/main/skills/h3-prompt-writing/references/ref-en.txt}{MiniMax-H3 full-reference prompt-writing guide}.}
The template retains the original instruction verbatim and asks the model
to preserve all other content, framing, camera motion, timing, and audio.
These added constraints guide generation only. Two MTVEdit-Bench chains
each use a reference image for one turn. All models receive it only on
that turn. For Figure~\ref{fig:keep-stability-trajectories}, a fixed \texttt{keep}
prompt asks the models to preserve the entire input, including shot
structure and synchronized audio. We save all prompts in JSON.

For Figure~\ref{fig:benchmark-trajectories}, we export each processed
source and turn output once using the default settings of Diffusers~0.43.0's
\texttt{encode\_video()}. The local visual judge compares each turn's input
and output against the original instruction and any reference image for
that turn (Section~\ref{sec:evaluation-protocol}). We compute TQ, VQR,
and PQ from the same saved MP4s.

\subsection{Qualitative Evaluation}
\label{sec:qualitative-evaluation}
All three models pass all ten turns of the chain in
Figure~\ref{fig:qualitative-trajectories} under the local visual editing
criterion, yet video quality diverges across models. In each row, the sign
reads \texttt{S U N} at turns~1 and~5 and \texttt{M O O N} at turn~10.
In the turn-10 frames, the sign shows uneven discoloration with MiniMax-H3
and purple-green banding with H3--Pika, while MTVEdit more closely preserves
the source frame's uniform sign color and floor reflections.

\begingroup
\setlength{\intextsep}{5pt}
\captionsetup{skip=6pt}
\begin{figure}[H]
  \centering
  \includegraphics[width=155mm]{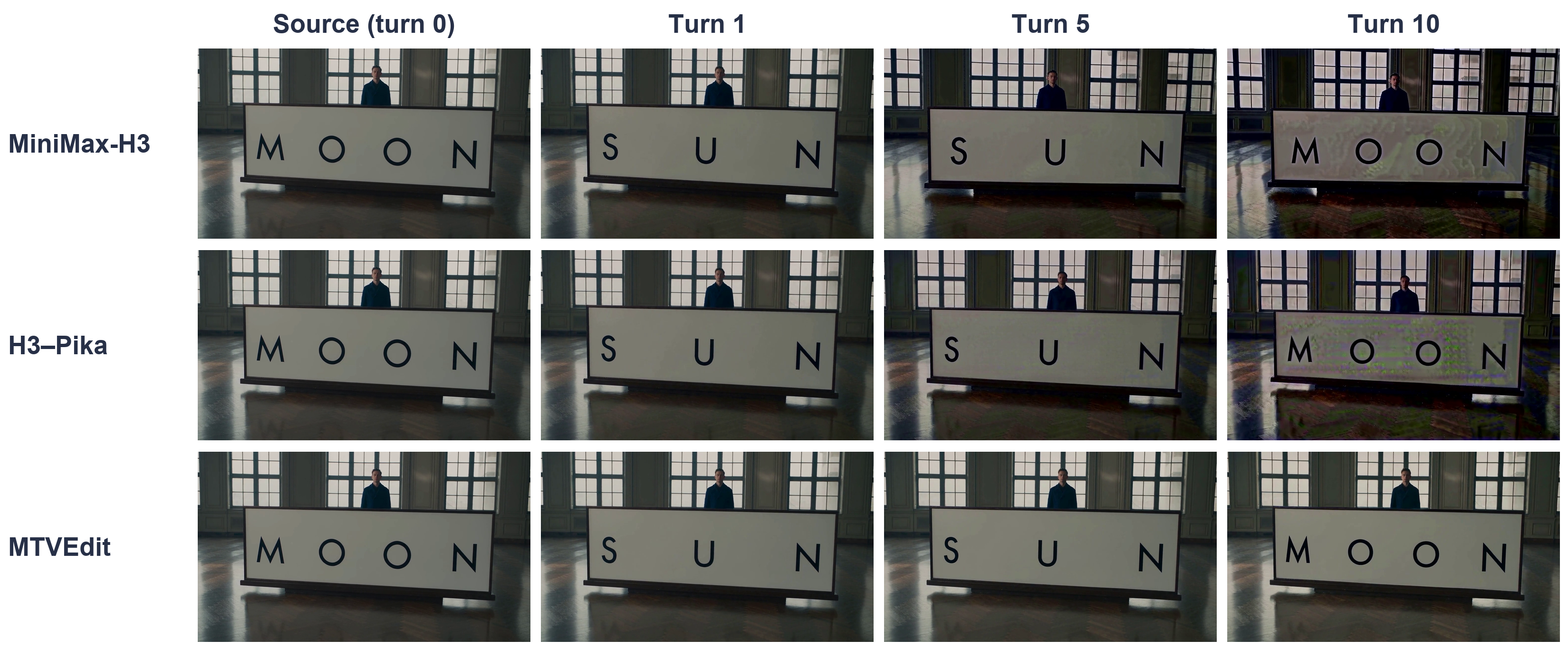}
  \caption{Qualitative comparison on MTVEdit-Bench sample~\texttt{000124}, a
    ten-turn \texttt{local\_loop} chain with target sign text alternating
    between \texttt{M O O N} and \texttt{S U N}. All panels use the same
    frame position.}
  \label{fig:qualitative-trajectories}
\end{figure}
\endgroup

\subsection{Quantitative Evaluation}
\label{sec:quantitative-evaluation}
\begin{figure}[H]
  \centering
  \newcommand{\TurnPanel}[9][0]{%
    \begin{scope}[shift={#2}]
      \pgfmathsetlengthmacro{\turnunit}{29.25mm/(#3-#1)}
      \pgfmathsetlengthmacro{\scoreunit}{17mm/(#5-#4)}
      \begin{scope}[x=\turnunit,y=\scoreunit]
        \begin{scope}[shift={(-#1,-#4)}]
          \foreach \level in {#6}{
            \draw[abstractink!13,line width=0.4pt] (#1,\level) -- (#3,\level);
            \node[tick,anchor=east,xshift=-0.9mm] at (#1,\level) {\level};
          }
          \draw[abstractink!60,line width=0.55pt] (#1,#5) -- (#1,#4) -- (#3,#4);
          \foreach \turn in {#1,...,#3}{
            \draw[abstractink!60,line width=0.55pt] (\turn,#4) -- ++(0,-0.85mm);
            \node[tick,anchor=north,yshift=-1.15mm] at (\turn,#4) {\turn};
          }
          \draw[hthree] plot coordinates {#7};
          \draw[pika] plot coordinates {#8};
          \draw[mtvedit] plot coordinates {#9};
        \end{scope}
      \end{scope}
    \end{scope}}
  \begin{tikzpicture}[x=1mm,y=1mm,font=\sffamily\small,text=abstractink,
    heading/.style={inner sep=0pt,font=\sffamily\small\bfseries},
    tick/.style={inner sep=0.5pt,font=\sffamily\scriptsize},
    series/.style={line width=0.85pt,line join=round},
    hthree/.style={series,abstractink!65,densely dotted},
    pika/.style={series,abstractink,solid},
    mtvedit/.style={series,accent!80!abstractink,densely dashed}]
    \path[use as bounding box] (0,0) rectangle (165,132.5);
    \draw[hthree] (28,130) -- (38,130);
    \node[anchor=west,inner sep=0pt] at (40,130) {MiniMax-H3};
    \draw[pika] (72,130) -- (82,130);
    \node[anchor=west,inner sep=0pt] at (84,130) {H3--Pika};
    \draw[mtvedit] (109,130) -- (119,130);
    \node[anchor=west,inner sep=0pt] at (121,130) {MTVEdit};
    \node[heading] at (34.125,122) {Editing success (\%) \(\uparrow\)};
    \node[heading] at (72.375,122) {Technical quality (TQ) \(\uparrow\)};
    \node[heading] at (110.625,122) {Frame quality (VQR) \(\uparrow\)};
    \node[heading] at (148.875,122) {Audio quality (PQ) \(\uparrow\)};
    \node[heading,anchor=west] at (0,114) {(a) MTVEdit-Bench (5-second local-edit subset)};
    \node[anchor=west,inner sep=0pt] at (0,98.5) {\shortstack[l]{5 turns\\\(n=12\)}};
    \TurnPanel[1]{(19.5,90)}{5}{40}{100}{40,60,80,100}
      {(1,75) (2,91.666667) (3,66.666667) (4,66.666667) (5,83.333333)}
      {(1,75) (2,75) (3,75) (4,66.666667) (5,66.666667)}
      {(1,75) (2,83.333333) (3,83.333333) (4,75) (5,66.666667)}
    \TurnPanel{(57.75,90)}{5}{10}{22}{10,14,18,22}
      {(0,19.939653) (1,18.970031) (2,19.109281) (3,19.027365) (4,19.267729) (5,19.011233)}
      {(0,19.939653) (1,18.710365) (2,18.876082) (3,18.379038) (4,18.497514) (5,17.529714)}
      {(0,19.939653) (1,18.979138) (2,19.158988) (3,19.019025) (4,19.5645) (5,19.407266)}
    \TurnPanel{(96,90)}{5}{3.0}{4.8}{3.0,3.6,4.2,4.8}
      {(0,4.385333) (1,4.462417) (2,4.477917) (3,4.487167) (4,4.460833) (5,4.3595)}
      {(0,4.385333) (1,4.423833) (2,4.438167) (3,4.373833) (4,4.3145) (5,4.204417)}
      {(0,4.385333) (1,4.4045) (2,4.437583) (3,4.456917) (4,4.478917) (5,4.48675)}
    \TurnPanel{(134.25,90)}{5}{4}{7.5}{4,5,6,7}
      {(0,6.380086) (1,6.319807) (2,6.226959) (3,6.07399) (4,5.721229) (5,5.290709)}
      {(0,6.380086) (1,6.25444) (2,6.246462) (3,6.00333) (4,5.670328) (5,5.132493)}
      {(0,6.380086) (1,6.304639) (2,6.303481) (3,6.308621) (4,6.330848) (5,6.330997)}
    \node[anchor=west,inner sep=0pt] at (0,74.5) {\shortstack[l]{10 turns\\\(n=8\)}};
    \TurnPanel[1]{(19.5,66)}{10}{40}{100}{40,60,80,100}
      {(1,75) (2,75) (3,75) (4,87.5) (5,87.5) (6,62.5) (7,62.5) (8,62.5) (9,87.5) (10,62.5)}
      {(1,75) (2,87.5) (3,75) (4,87.5) (5,87.5) (6,87.5) (7,75) (8,87.5) (9,87.5) (10,75)}
      {(1,75) (2,75) (3,75) (4,87.5) (5,75) (6,50) (7,62.5) (8,75) (9,75) (10,75)}
    \TurnPanel{(57.75,66)}{10}{10}{22}{10,14,18,22}
      {(0,15.438574) (1,14.981432) (2,13.4208) (3,14.695158) (4,13.915366) (5,14.523878) (6,13.805198) (7,14.448596) (8,13.81628) (9,14.367832) (10,13.706769)}
      {(0,15.438574) (1,14.730127) (2,14.548766) (3,14.786815) (4,13.573558) (5,13.475865) (6,12.395471) (7,12.704907) (8,11.873693) (9,11.77805) (10,11.194697)}
      {(0,15.438574) (1,14.718938) (2,14.457666) (3,14.739077) (4,14.282139) (5,14.648006) (6,14.231365) (7,14.497916) (8,14.252966) (9,14.390895) (10,14.205132)}
    \TurnPanel{(96,66)}{10}{3.0}{4.8}{3.0,3.6,4.2,4.8}
      {(0,4.257875) (1,4.32875) (2,4.095) (3,4.12875) (4,4.13325) (5,4.093875) (6,4.045) (7,4.043) (8,3.932375) (9,3.994375) (10,3.9415)}
      {(0,4.257875) (1,4.234) (2,4.20325) (3,4.19875) (4,4.113625) (5,4.0265) (6,3.882) (7,3.772625) (8,3.61325) (9,3.465) (10,3.230875)}
      {(0,4.257875) (1,4.237625) (2,4.2425) (3,4.253375) (4,4.280875) (5,4.294375) (6,4.300375) (7,4.291) (8,4.289) (9,4.297625) (10,4.27925)}
    \TurnPanel{(134.25,66)}{10}{4}{7.5}{4,5,6,7}
      {(0,6.695704) (1,6.556565) (2,6.477355) (3,6.24902) (4,5.732373) (5,5.428664) (6,5.155685) (7,4.894845) (8,4.485871) (9,4.435696) (10,4.343009)}
      {(0,6.695704) (1,6.517909) (2,6.391155) (3,6.294425) (4,5.877155) (5,5.341658) (6,4.926032) (7,4.682848) (8,4.445525) (9,4.36846) (10,4.416676)}
      {(0,6.695704) (1,6.576372) (2,6.58741) (3,6.554935) (4,6.50958) (5,6.481405) (6,6.465423) (7,6.414858) (8,6.352418) (9,6.323743) (10,6.310147)}
    \node[heading,anchor=west] at (0,58) {(b) MTVEdit-Bench-H3};
    \node[anchor=west,inner sep=0pt] at (0,42.5) {\shortstack[l]{5 turns\\\(n=115\)}};
    \TurnPanel[1]{(19.5,34)}{5}{40}{100}{40,60,80,100}
      {(1,80.869565) (2,78.26087) (3,74.782609) (4,64.347826) (5,73.043478)}
      {(1,85.217391) (2,89.565217) (3,83.478261) (4,82.608696) (5,82.608696)}
      {(1,81.73913) (2,82.608696) (3,77.391304) (4,79.130435) (5,74.782609)}
    \TurnPanel{(57.75,34)}{5}{16}{20.5}{16,17.5,19,20.5}
      {(0,19.628569) (1,19.31719) (2,19.212365) (3,19.208782) (4,19.350231) (5,19.175735)}
      {(0,19.628569) (1,19.280913) (2,19.266352) (3,19.057686) (4,19.096309) (5,18.881546)}
      {(0,19.628569) (1,19.218645) (2,19.069839) (3,19.063159) (4,19.240652) (5,19.300535)}
    \TurnPanel{(96,34)}{5}{3.75}{4.75}{3.75,4.00,4.25,4.50,4.75}
      {(0,4.655061) (1,4.596435) (2,4.571591) (3,4.563043) (4,4.530539) (5,4.510322)}
      {(0,4.655061) (1,4.60527) (2,4.595548) (3,4.56993) (4,4.541461) (5,4.473922)}
      {(0,4.655061) (1,4.603035) (2,4.60267) (3,4.60573) (4,4.6088) (5,4.60667)}
    \TurnPanel{(134.25,34)}{5}{4}{7.5}{4,5,6,7}
      {(0,6.925376) (1,6.937272) (2,6.868669) (3,6.764622) (4,6.604018) (5,6.376848)}
      {(0,6.925376) (1,6.933457) (2,6.90566) (3,6.795349) (4,6.587552) (5,6.323401)}
      {(0,6.925376) (1,6.924604) (2,6.907105) (3,6.874547) (4,6.834198) (5,6.807083)}
    \node[anchor=west,inner sep=0pt] at (0,18.5) {\shortstack[l]{10 turns\\\(n=85\)}};
    \TurnPanel[1]{(19.5,10)}{10}{40}{100}{40,60,80,100}
      {(1,82.352941) (2,75.294118) (3,78.823529) (4,75.294118) (5,81.176471) (6,80) (7,68.235294) (8,76.470588) (9,75.294118) (10,71.764706)}
      {(1,91.764706) (2,88.235294) (3,88.235294) (4,87.058824) (5,89.411765) (6,82.352941) (7,85.882353) (8,78.823529) (9,85.882353) (10,88.235294)}
      {(1,90.588235) (2,87.058824) (3,83.529412) (4,80) (5,84.705882) (6,83.529412) (7,82.352941) (8,88.235294) (9,87.058824) (10,82.352941)}
    \TurnPanel{(57.75,10)}{10}{16}{20.5}{16,17.5,19,20.5}
      {(0,20.083898) (1,19.694371) (2,19.705387) (3,19.579019) (4,19.344938) (5,19.180281) (6,19.085863) (7,18.774329) (8,18.490943) (9,18.358944) (10,18.146418)}
      {(0,20.083898) (1,19.820819) (2,19.811893) (3,19.754097) (4,19.477776) (5,19.019196) (6,18.601381) (7,18.081972) (8,17.576783) (9,17.03715) (10,16.466759)}
      {(0,20.083898) (1,19.657866) (2,19.707951) (3,19.752108) (4,19.717273) (5,19.80496) (6,19.669683) (7,19.697985) (8,19.563957) (9,19.48564) (10,19.359076)}
    \TurnPanel{(96,10)}{10}{3.75}{4.75}{3.75,4.00,4.25,4.50,4.75}
      {(0,4.568529) (1,4.507671) (2,4.517153) (3,4.519953) (4,4.509635) (5,4.475659) (6,4.457918) (7,4.404824) (8,4.390765) (9,4.316141) (10,4.231165)}
      {(0,4.568529) (1,4.523694) (2,4.537071) (3,4.529106) (4,4.491824) (5,4.429565) (6,4.367871) (7,4.274012) (8,4.185588) (9,4.030965) (10,3.868047)}
      {(0,4.568529) (1,4.509635) (2,4.520024) (3,4.535729) (4,4.543118) (5,4.533718) (6,4.540859) (7,4.532235) (8,4.535376) (9,4.525788) (10,4.518871)}
    \TurnPanel{(134.25,10)}{10}{4}{7.5}{4,5,6,7}
      {(0,7.099329) (1,7.122346) (2,7.079344) (3,6.98523) (4,6.793114) (5,6.501574) (6,6.159571) (7,5.704605) (8,5.333949) (9,5.020672) (10,4.827876)}
      {(0,7.099329) (1,7.163712) (2,7.130472) (3,7.030027) (4,6.823645) (5,6.470816) (6,6.035263) (7,5.560519) (8,5.106712) (9,4.80969) (10,4.635311)}
      {(0,7.099329) (1,7.111483) (2,7.084362) (3,7.025052) (4,6.995115) (5,6.932311) (6,6.886307) (7,6.804518) (8,6.715154) (9,6.622749) (10,6.50784)}
    \node[inner sep=0pt] at (91.5,1.3) {Edit turn};
  \end{tikzpicture}
  \caption{Per-turn means on (a) the five-second local-edit subset of MTVEdit-Bench and
    (b) MTVEdit-Bench-H3. Each row shows \(n\) scheduled chains. Editing success starts
    at turn~1. TQ, VQR, and PQ start at the source (turn~0) and use clips scorable for
    all three models. Each metric uses the same vertical scale for both chain lengths
    within a benchmark. Higher is better for all four metrics.}
  \label{fig:benchmark-trajectories}
\end{figure}
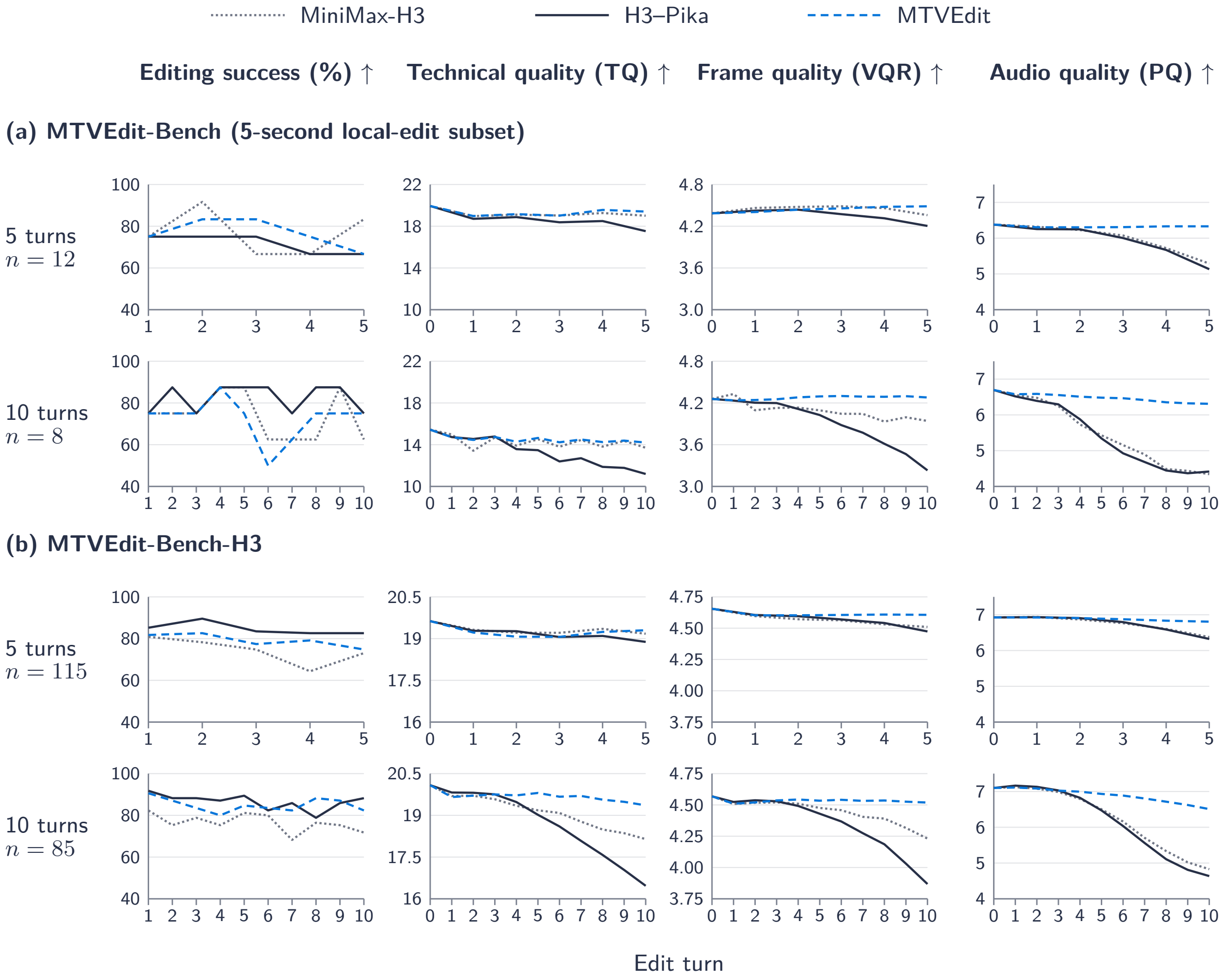

We evaluate three models on the same 1,565 local visual editing turns
across 220 chains, yielding 4,695 edited videos
(Figure~\ref{fig:benchmark-trajectories}). MTVEdit leads in final-turn TQ,
VQR, and PQ in all four groups but trails H3--Pika in average editing
success in three of them (Table~\ref{tab:editing-results}).

\begingroup
\setlength{\parskip}{0pt}
\titlespacing*{\paragraph}{0pt}{1.2ex}{1em}
\vspace{-\intextsep}
\paragraph{Editing success.}
On MTVEdit-Bench-H3, MTVEdit trails H3--Pika in average success on
five-turn chains (79.1\% vs.\ 84.7\%). Across the 850 edits in ten-turn
chains, the gap (84.9\% vs.\ 86.6\%) is smaller than at turn~10 alone
(82.4\% vs.\ 88.2\%). MTVEdit's ATSR@10 is slightly higher (47.1\% vs.\
44.7\%) because its failures (128 vs.\ 114) affect fewer chains (45 vs.\
47). On MTVEdit-Bench, MTVEdit leads in average success on five-turn
chains but trails on ten-turn chains.

\paragraph{Audio-visual quality.}
MTVEdit leads H3--Pika in mean \(\Delta\mathrm{TQ}\), \(\Delta\mathrm{VQR}\),
and \(\Delta\mathrm{PQ}\) in all four groups (Table~\ref{tab:editing-results}).
The gaps are larger in the ten-turn group on each benchmark. Mean VQR
holds steady or rises slightly from the first edit to the last for MTVEdit
but declines for H3--Pika. On the 85 ten-turn MTVEdit-Bench-H3 chains,
MTVEdit trails H3--Pika slightly on all three metrics at turn~1, leads by
turn~4, and widens its lead thereafter (Figure~\ref{fig:benchmark-trajectories}b).
From turn~1 to turn~10, TQ falls by 0.30 points for MTVEdit and 3.35 for
H3--Pika. Although all edits target visual content, PQ falls by 0.60 points
for MTVEdit and 2.53 for H3--Pika.

\paragraph{Quality on jointly successful chains.}
Table~\ref{tab:joint-success-quality} includes only chains where both
models pass every turn under the local visual criterion
(Section~\ref{sec:evaluation-protocol}). All three mean changes favor
MTVEdit on both MTVEdit-Bench-H3 subsets (43 five-turn and 29 ten-turn
chains). MTVEdit exceeds H3--Pika on all 29 ten-turn chains in
\(\Delta\mathrm{VQR}\) (mean \(+0.051\) vs.\ \(-0.786\)) and
\(\Delta\mathrm{PQ}\) (mean \(-0.55\) vs.\ \(-2.76\)). It leads in
\(\Delta\mathrm{TQ}\) on 23 of 29. The MTVEdit-Bench subsets (\(n=5\)
and \(n=3\)) support only descriptive comparisons. The quality advantage
persists when both models pass every edit, though edit magnitudes may
differ. We next measure drift under a fixed \texttt{keep} instruction
(Section~\ref{sec:keep-stability}).
\par\endgroup

\begingroup
\setlength{\intextsep}{5pt plus 1pt minus 1pt}
\captionsetup[table]{skip=5pt}
\begin{table}[H]
  \centering\small
  \caption{Results by benchmark and chain length (\(n\) scheduled chains).
    We evaluate the 20 five-second local visual editing chains from MTVEdit-Bench
    and all 200 chains from MTVEdit-Bench-H3.
    Avg.\ Success covers all scheduled edits, Final Success only the last edit per chain.
    ATSR requires every edit to pass. Each \(\Delta\) is the mean change from turn~1
    to the final turn. Bold marks the highest values, including ties.}
  \label{tab:editing-results}
  \setlength{\tabcolsep}{3pt}
  \begin{tabular*}{\linewidth}{@{}l@{\extracolsep{\fill}}ccccccccc@{}}
    \toprule
    & \multicolumn{3}{c}{Editing performance (\%)} & \multicolumn{3}{c}{Final-turn quality}
      & \multicolumn{3}{c@{}}{Change from turn~1} \\
    \cmidrule(lr){2-4}\cmidrule(lr){5-7}\cmidrule(l){8-10}
    Model & Avg.\ Success\,\(\uparrow\) & Final Success\,\(\uparrow\) & ATSR\,\(\uparrow\)
      & TQ\,\(\uparrow\) & VQR\,\(\uparrow\) & PQ\,\(\uparrow\)
      & \(\Delta\mathrm{TQ}\uparrow\) & \(\Delta\mathrm{VQR}\uparrow\) & \(\Delta\mathrm{PQ}\uparrow\) \\
    \midrule
    \multicolumn{10}{@{}l}{\emph{MTVEdit-Bench \(\cdot\) 5 turns (\(n=12\))}} \\[2pt]
    MiniMax-H3 & \textbf{76.7} & \textbf{83.3} & 41.7 & 19.01 & 4.360 & 5.29 & \(+\)0.04 & \(-\)0.103 & \(-\)1.03 \\
    H3--Pika & 71.7 & 66.7 & \textbf{58.3} & 17.53 & 4.204 & 5.13 & \(-\)1.18 & \(-\)0.219 & \(-\)1.12 \\
    MTVEdit & \textbf{76.7} & 66.7 & 50.0 & \textbf{19.41} & \textbf{4.487} & \textbf{6.33} & \textbf{\(+\)0.43} & \textbf{\(+\)0.082} & \textbf{\(+\)0.03} \\
    \midrule
    \multicolumn{10}{@{}l}{\emph{MTVEdit-Bench \(\cdot\) 10 turns (\(n=8\))}} \\[2pt]
    MiniMax-H3 & 73.8 & 62.5 & 25.0 & 13.71 & 3.942 & 4.34 & \(-\)1.27 & \(-\)0.387 & \(-\)2.21 \\
    H3--Pika & \textbf{82.5} & \textbf{75.0} & \textbf{50.0} & 11.19 & 3.231 & 4.42 & \(-\)3.54 & \(-\)1.003 & \(-\)2.10 \\
    MTVEdit & 72.5 & \textbf{75.0} & 37.5 & \textbf{14.21} & \textbf{4.279} & \textbf{6.31} & \textbf{\(-\)0.51} & \textbf{\(+\)0.042} & \textbf{\(-\)0.27} \\
    \midrule
    \multicolumn{10}{@{}l}{\emph{MTVEdit-Bench-H3 \(\cdot\) 5 turns (\(n=115\))}} \\[2pt]
    MiniMax-H3 & 74.3 & 73.0 & 34.8 & 19.18 & 4.510 & 6.38 & \(-\)0.14 & \(-\)0.086 & \(-\)0.56 \\
    H3--Pika & \textbf{84.7} & \textbf{82.6} & \textbf{52.2} & 18.88 & 4.474 & 6.32 & \(-\)0.40 & \(-\)0.131 & \(-\)0.61 \\
    MTVEdit & 79.1 & 74.8 & 43.5 & \textbf{19.30} & \textbf{4.607} & \textbf{6.81} & \textbf{\(+\)0.08} & \textbf{\(+\)0.004} & \textbf{\(-\)0.12} \\
    \midrule
    \multicolumn{10}{@{}l}{\emph{MTVEdit-Bench-H3 \(\cdot\) 10 turns (\(n=85\))}} \\[2pt]
    MiniMax-H3 & 76.5 & 71.8 & 27.1 & 18.15 & 4.231 & 4.83 & \(-\)1.55 & \(-\)0.277 & \(-\)2.29 \\
    H3--Pika & \textbf{86.6} & \textbf{88.2} & 44.7 & 16.47 & 3.868 & 4.64 & \(-\)3.35 & \(-\)0.656 & \(-\)2.53 \\
    MTVEdit & 84.9 & 82.4 & \textbf{47.1} & \textbf{19.36} & \textbf{4.519} & \textbf{6.51} & \textbf{\(-\)0.30} & \textbf{\(+\)0.009} & \textbf{\(-\)0.60} \\
    \bottomrule
  \end{tabular*}
\end{table}
\vspace{4pt}
\begin{table}[H]
  \centering\small
  \caption{Mean change from turn~1 to the final turn on chains where both models
    passed every edit. We select these chains from the five-second local visual editing
    subset of MTVEdit-Bench and the full MTVEdit-Bench-H3 test set.
    \emph{Chains} reports jointly successful chains / scheduled chains.
    Bold marks the higher value.}
  \label{tab:joint-success-quality}
  \setlength{\tabcolsep}{3pt}
  \begin{tabular*}{\linewidth}{@{}l@{\extracolsep{\fill}}cccccccc@{}}
    \toprule
    & & & \multicolumn{3}{c}{H3--Pika} & \multicolumn{3}{c@{}}{MTVEdit} \\
    \cmidrule(lr){4-6}\cmidrule(l){7-9}
    Benchmark & Turns & Chains
      & \(\Delta\mathrm{TQ}\uparrow\) & \(\Delta\mathrm{VQR}\uparrow\) & \(\Delta\mathrm{PQ}\uparrow\)
      & \(\Delta\mathrm{TQ}\uparrow\) & \(\Delta\mathrm{VQR}\uparrow\) & \(\Delta\mathrm{PQ}\uparrow\) \\
    \midrule
    MTVEdit-Bench & 5 & 5/12 & \(-2.53\) & \(-0.267\) & \(-1.15\) & \textbf{\(+\)0.14} & \textbf{\(+\)0.100} & \textbf{\(+\)0.06} \\
     & 10 & 3/8 & \(-4.17\) & \(-1.562\) & \(-1.81\) & \textbf{\(-\)1.09} & \textbf{\(+\)0.002} & \textbf{\(-\)0.20} \\
    \addlinespace[3pt]
    MTVEdit-Bench-H3 & 5 & 43/115 & \(-0.21\) & \(-0.125\) & \(-0.69\) & \textbf{\(+\)0.28} & \textbf{\phantom{\(+\)}0.000} & \textbf{\(-\)0.12} \\
     & 10 & 29/85 & \(-3.22\) & \(-0.786\) & \(-2.76\) & \textbf{\(-\)0.39} & \textbf{\(+\)0.051} & \textbf{\(-\)0.55} \\
    \bottomrule
  \end{tabular*}
\end{table}
\endgroup

\subsection{Stability under Repeated Keep Edits}
\label{sec:keep-stability}
At each turn, the fixed \texttt{keep} instruction asks the model to preserve
the video and audio content of its current input. We measure cumulative
drift against the same turn-0 reference for each clip. We include outputs
with unintended shot changes and assign no per-turn pass/fail judgments.
We reuse the sources from Figure~\ref{fig:benchmark-trajectories}, fixed
before inspecting model outputs (20 five-second MTVEdit-Bench clips and
200 MTVEdit-Bench-H3 clips). For each clip, all three models start from
the same video and audio latents and perform ten Keep edits, passing
the output latents directly to the next turn.

\paragraph{Cumulative audio-visual drift.}
We use the same temporal scoring windows as in Section~\ref{sec:evaluation-protocol}.
For the Keep control, we decode the shared starting latents to obtain
the turn-0 reference frames and stereo waveform. At every turn, we compare
the decoded output with this reference before MP4 export.
For each clip, let \(s_t\) be the mean MS-SSIM~\cite{wang2003msssim} between
timestamp-aligned RGB frames from turn \(t\) and turn~0. The reference has
unit similarity with itself (\(s_0=1\)), so we report
\(\Delta\text{MS-SSIM}_t=s_t-1\). For audio, log-Mel L1 measures the mean
absolute difference between the output and reference log-Mel spectrograms
over both channels (32\,kHz stereo, 128 Mel bands). Both metrics are zero at turn 0.
A more negative \(\Delta\)MS-SSIM indicates greater loss of visual
structure, and a larger log-Mel L1 indicates greater spectral drift.
We give equal weight to clips scorable for all three models.

\begin{figure}[H]
  \centering
  \begin{tikzpicture}[x=1mm,y=1mm,font=\sffamily\small,text=abstractink,
  panel title/.style={anchor=west,inner sep=0pt,font=\sffamily\small\bfseries},
  metric title/.style={inner sep=0pt,font=\sffamily\small\bfseries},
  dataset row/.style={y=1.2mm},
  tick label/.style={font=\sffamily\scriptsize,inner sep=1pt}]
  \path[use as bounding box] (0,0) rectangle (165,108);
  \draw[abstractink!65,densely dotted,line width=0.85pt] (28,105.5) -- (38,105.5);
  \node[anchor=west,inner sep=0pt] at (40,105.5) {MiniMax-H3};
  \draw[abstractink,solid,line width=0.85pt] (72,105.5) -- (82,105.5);
  \node[anchor=west,inner sep=0pt] at (84,105.5) {H3--Pika};
  \draw[accent!80!abstractink,densely dashed,line width=0.85pt] (109,105.5) -- (119,105.5);
  \node[anchor=west,inner sep=0pt] at (121,105.5) {MTVEdit};
  \begin{scope}[shift={(0,49)},dataset row]
    \node[panel title] at (0,39) {(a) MTVEdit-Bench (5-second local-edit subset)\quad \textnormal{\(n=20\)}};
    \node[metric title] at (41,34.8) {\(\Delta\)MS-SSIM \(\uparrow\)};
    \node[metric title] at (124,34.8) {log-Mel L1 \(\downarrow\)};
    \begin{scope}[shift={(8,0)}]
      \draw[abstractink!13,line width=0.45pt] (0,9.000) -- (66,9.000);
      \node[tick label,anchor=east] at (-1,9.000) {\(-0.8\)};
      \draw[abstractink!13,line width=0.45pt] (0,14.500) -- (66,14.500);
      \node[tick label,anchor=east] at (-1,14.500) {\(-0.6\)};
      \draw[abstractink!13,line width=0.45pt] (0,20.000) -- (66,20.000);
      \node[tick label,anchor=east] at (-1,20.000) {\(-0.4\)};
      \draw[abstractink!13,line width=0.45pt] (0,25.500) -- (66,25.500);
      \node[tick label,anchor=east] at (-1,25.500) {\(-0.2\)};
      \draw[abstractink!13,line width=0.45pt] (0,31.000) -- (66,31.000);
      \node[tick label,anchor=east] at (-1,31.000) {\(0\)};
      \draw[abstractink!60,line width=0.6pt] (0,31) -- (0,9) -- (66,9);
      \draw[abstractink!60,line width=0.6pt] (0.0,9) -- (0.0,7.8);
      \node[tick label,anchor=north] at (0.0,7.6) {0};
      \draw[abstractink!60,line width=0.6pt] (6.6,9) -- (6.6,7.8);
      \node[tick label,anchor=north] at (6.6,7.6) {1};
      \draw[abstractink!60,line width=0.6pt] (13.2,9) -- (13.2,7.8);
      \node[tick label,anchor=north] at (13.2,7.6) {2};
      \draw[abstractink!60,line width=0.6pt] (19.8,9) -- (19.8,7.8);
      \node[tick label,anchor=north] at (19.8,7.6) {3};
      \draw[abstractink!60,line width=0.6pt] (26.4,9) -- (26.4,7.8);
      \node[tick label,anchor=north] at (26.4,7.6) {4};
      \draw[abstractink!60,line width=0.6pt] (33.0,9) -- (33.0,7.8);
      \node[tick label,anchor=north] at (33.0,7.6) {5};
      \draw[abstractink!60,line width=0.6pt] (39.6,9) -- (39.6,7.8);
      \node[tick label,anchor=north] at (39.6,7.6) {6};
      \draw[abstractink!60,line width=0.6pt] (46.2,9) -- (46.2,7.8);
      \node[tick label,anchor=north] at (46.2,7.6) {7};
      \draw[abstractink!60,line width=0.6pt] (52.8,9) -- (52.8,7.8);
      \node[tick label,anchor=north] at (52.8,7.6) {8};
      \draw[abstractink!60,line width=0.6pt] (59.4,9) -- (59.4,7.8);
      \node[tick label,anchor=north] at (59.4,7.6) {9};
      \draw[abstractink!60,line width=0.6pt] (66.0,9) -- (66.0,7.8);
      \node[tick label,anchor=north] at (66.0,7.6) {10};
      \fill[abstractink!65,opacity=0.14] plot coordinates {(0.000,31.000) (6.600,24.353) (13.200,20.223) (19.800,17.963) (26.400,17.253) (33.000,16.276) (39.600,14.782) (46.200,14.036) (52.800,13.267) (59.400,12.519) (66.000,11.895) (66.000,16.066) (59.400,16.638) (52.800,17.376) (46.200,18.398) (39.600,19.301) (33.000,21.288) (26.400,22.418) (19.800,23.411) (13.200,25.721) (6.600,28.840) (0.000,31.000)} -- cycle;
      \fill[abstractink,opacity=0.14] plot coordinates {(0.000,31.000) (6.600,27.691) (13.200,26.026) (19.800,24.749) (26.400,22.120) (33.000,20.813) (39.600,19.508) (46.200,18.359) (52.800,17.329) (59.400,16.208) (66.000,15.206) (66.000,18.834) (59.400,19.878) (52.800,20.759) (46.200,21.897) (39.600,23.120) (33.000,24.378) (26.400,25.538) (19.800,27.184) (13.200,28.419) (6.600,29.804) (0.000,31.000)} -- cycle;
      \fill[accent!80!abstractink,opacity=0.14] plot coordinates {(0.000,31.000) (6.600,30.827) (13.200,28.660) (19.800,28.598) (26.400,28.384) (33.000,28.239) (39.600,28.249) (46.200,28.123) (52.800,27.970) (59.400,26.487) (66.000,26.447) (66.000,29.652) (59.400,29.786) (52.800,30.119) (46.200,30.250) (39.600,30.390) (33.000,30.493) (26.400,30.582) (19.800,30.686) (13.200,30.774) (6.600,30.877) (0.000,31.000)} -- cycle;
      \draw[abstractink!65,densely dotted,line width=0.85pt] plot coordinates {(0.000,31.000) (6.600,26.791) (13.200,22.898) (19.800,20.761) (26.400,19.843) (33.000,18.706) (39.600,16.994) (46.200,16.179) (52.800,15.260) (59.400,14.618) (66.000,14.055)};
      \draw[abstractink,solid,line width=0.85pt] plot coordinates {(0.000,31.000) (6.600,28.974) (13.200,27.380) (19.800,25.986) (26.400,23.989) (33.000,22.708) (39.600,21.442) (46.200,20.115) (52.800,19.044) (59.400,18.008) (66.000,17.035)};
      \draw[accent!80!abstractink,densely dashed,line width=0.85pt] plot coordinates {(0.000,31.000) (6.600,30.853) (13.200,30.022) (19.800,29.930) (26.400,29.832) (33.000,29.723) (39.600,29.603) (46.200,29.470) (52.800,29.324) (59.400,28.455) (66.000,28.282)};
    \end{scope}
    \begin{scope}[shift={(91,0)}]
      \draw[abstractink!13,line width=0.45pt] (0,9.000) -- (66,9.000);
      \node[tick label,anchor=east] at (-1,9.000) {\(0\)};
      \draw[abstractink!13,line width=0.45pt] (0,14.500) -- (66,14.500);
      \node[tick label,anchor=east] at (-1,14.500) {\(0.5\)};
      \draw[abstractink!13,line width=0.45pt] (0,20.000) -- (66,20.000);
      \node[tick label,anchor=east] at (-1,20.000) {\(1\)};
      \draw[abstractink!13,line width=0.45pt] (0,25.500) -- (66,25.500);
      \node[tick label,anchor=east] at (-1,25.500) {\(1.5\)};
      \draw[abstractink!13,line width=0.45pt] (0,31.000) -- (66,31.000);
      \node[tick label,anchor=east] at (-1,31.000) {\(2\)};
      \draw[abstractink!60,line width=0.6pt] (0,31) -- (0,9) -- (66,9);
      \draw[abstractink!60,line width=0.6pt] (0.0,9) -- (0.0,7.8);
      \node[tick label,anchor=north] at (0.0,7.6) {0};
      \draw[abstractink!60,line width=0.6pt] (6.6,9) -- (6.6,7.8);
      \node[tick label,anchor=north] at (6.6,7.6) {1};
      \draw[abstractink!60,line width=0.6pt] (13.2,9) -- (13.2,7.8);
      \node[tick label,anchor=north] at (13.2,7.6) {2};
      \draw[abstractink!60,line width=0.6pt] (19.8,9) -- (19.8,7.8);
      \node[tick label,anchor=north] at (19.8,7.6) {3};
      \draw[abstractink!60,line width=0.6pt] (26.4,9) -- (26.4,7.8);
      \node[tick label,anchor=north] at (26.4,7.6) {4};
      \draw[abstractink!60,line width=0.6pt] (33.0,9) -- (33.0,7.8);
      \node[tick label,anchor=north] at (33.0,7.6) {5};
      \draw[abstractink!60,line width=0.6pt] (39.6,9) -- (39.6,7.8);
      \node[tick label,anchor=north] at (39.6,7.6) {6};
      \draw[abstractink!60,line width=0.6pt] (46.2,9) -- (46.2,7.8);
      \node[tick label,anchor=north] at (46.2,7.6) {7};
      \draw[abstractink!60,line width=0.6pt] (52.8,9) -- (52.8,7.8);
      \node[tick label,anchor=north] at (52.8,7.6) {8};
      \draw[abstractink!60,line width=0.6pt] (59.4,9) -- (59.4,7.8);
      \node[tick label,anchor=north] at (59.4,7.6) {9};
      \draw[abstractink!60,line width=0.6pt] (66.0,9) -- (66.0,7.8);
      \node[tick label,anchor=north] at (66.0,7.6) {10};
      \fill[abstractink!65,opacity=0.14] plot coordinates {(0.000,9.000) (6.600,12.437) (13.200,14.356) (19.800,16.332) (26.400,18.311) (33.000,20.365) (39.600,22.443) (46.200,23.693) (52.800,24.643) (59.400,25.387) (66.000,26.105) (66.000,27.824) (59.400,27.243) (52.800,26.545) (46.200,25.732) (39.600,24.766) (33.000,22.951) (26.400,20.626) (19.800,18.082) (13.200,15.726) (6.600,13.390) (0.000,9.000)} -- cycle;
      \fill[abstractink,opacity=0.14] plot coordinates {(0.000,9.000) (6.600,12.349) (13.200,14.534) (19.800,16.849) (26.400,19.073) (33.000,21.308) (39.600,22.876) (46.200,23.820) (52.800,24.401) (59.400,24.880) (66.000,25.436) (66.000,26.837) (59.400,26.245) (52.800,26.038) (46.200,25.762) (39.600,25.259) (33.000,23.875) (26.400,21.642) (19.800,18.843) (13.200,16.087) (6.600,13.483) (0.000,9.000)} -- cycle;
      \fill[accent!80!abstractink,opacity=0.14] plot coordinates {(0.000,9.000) (6.600,10.434) (13.200,11.284) (19.800,11.944) (26.400,12.512) (33.000,12.997) (39.600,13.458) (46.200,13.874) (52.800,14.259) (59.400,14.599) (66.000,15.006) (66.000,15.717) (59.400,15.266) (52.800,14.846) (46.200,14.383) (39.600,13.920) (33.000,13.395) (26.400,12.866) (19.800,12.242) (13.200,11.536) (6.600,10.604) (0.000,9.000)} -- cycle;
      \draw[abstractink!65,densely dotted,line width=0.85pt] plot coordinates {(0.000,9.000) (6.600,12.924) (13.200,15.053) (19.800,17.207) (26.400,19.570) (33.000,21.816) (39.600,23.568) (46.200,24.765) (52.800,25.644) (59.400,26.376) (66.000,26.918)};
      \draw[abstractink,solid,line width=0.85pt] plot coordinates {(0.000,9.000) (6.600,12.906) (13.200,15.312) (19.800,17.831) (26.400,20.458) (33.000,22.684) (39.600,24.075) (46.200,24.853) (52.800,25.285) (59.400,25.645) (66.000,26.137)};
      \draw[accent!80!abstractink,densely dashed,line width=0.85pt] plot coordinates {(0.000,9.000) (6.600,10.523) (13.200,11.403) (19.800,12.098) (26.400,12.687) (33.000,13.199) (39.600,13.677) (46.200,14.122) (52.800,14.547) (59.400,14.955) (66.000,15.359)};
    \end{scope}
  \end{scope}
  \begin{scope}[dataset row]
    \node[panel title] at (0,39) {(b) MTVEdit-Bench-H3\quad \textnormal{\(n=200\)}};
    \node[metric title] at (41,34.8) {\(\Delta\)MS-SSIM \(\uparrow\)};
    \node[metric title] at (124,34.8) {log-Mel L1 \(\downarrow\)};
    \begin{scope}[shift={(8,0)}]
      \draw[abstractink!13,line width=0.45pt] (0,9.000) -- (66,9.000);
      \node[tick label,anchor=east] at (-1,9.000) {\(-0.8\)};
      \draw[abstractink!13,line width=0.45pt] (0,14.500) -- (66,14.500);
      \node[tick label,anchor=east] at (-1,14.500) {\(-0.6\)};
      \draw[abstractink!13,line width=0.45pt] (0,20.000) -- (66,20.000);
      \node[tick label,anchor=east] at (-1,20.000) {\(-0.4\)};
      \draw[abstractink!13,line width=0.45pt] (0,25.500) -- (66,25.500);
      \node[tick label,anchor=east] at (-1,25.500) {\(-0.2\)};
      \draw[abstractink!13,line width=0.45pt] (0,31.000) -- (66,31.000);
      \node[tick label,anchor=east] at (-1,31.000) {\(0\)};
      \draw[abstractink!60,line width=0.6pt] (0,31) -- (0,9) -- (66,9);
      \draw[abstractink!60,line width=0.6pt] (0.0,9) -- (0.0,7.8);
      \node[tick label,anchor=north] at (0.0,7.6) {0};
      \draw[abstractink!60,line width=0.6pt] (6.6,9) -- (6.6,7.8);
      \node[tick label,anchor=north] at (6.6,7.6) {1};
      \draw[abstractink!60,line width=0.6pt] (13.2,9) -- (13.2,7.8);
      \node[tick label,anchor=north] at (13.2,7.6) {2};
      \draw[abstractink!60,line width=0.6pt] (19.8,9) -- (19.8,7.8);
      \node[tick label,anchor=north] at (19.8,7.6) {3};
      \draw[abstractink!60,line width=0.6pt] (26.4,9) -- (26.4,7.8);
      \node[tick label,anchor=north] at (26.4,7.6) {4};
      \draw[abstractink!60,line width=0.6pt] (33.0,9) -- (33.0,7.8);
      \node[tick label,anchor=north] at (33.0,7.6) {5};
      \draw[abstractink!60,line width=0.6pt] (39.6,9) -- (39.6,7.8);
      \node[tick label,anchor=north] at (39.6,7.6) {6};
      \draw[abstractink!60,line width=0.6pt] (46.2,9) -- (46.2,7.8);
      \node[tick label,anchor=north] at (46.2,7.6) {7};
      \draw[abstractink!60,line width=0.6pt] (52.8,9) -- (52.8,7.8);
      \node[tick label,anchor=north] at (52.8,7.6) {8};
      \draw[abstractink!60,line width=0.6pt] (59.4,9) -- (59.4,7.8);
      \node[tick label,anchor=north] at (59.4,7.6) {9};
      \draw[abstractink!60,line width=0.6pt] (66.0,9) -- (66.0,7.8);
      \node[tick label,anchor=north] at (66.0,7.6) {10};
      \fill[abstractink!65,opacity=0.14] plot coordinates {(0.000,31.000) (6.600,23.084) (13.200,18.735) (19.800,16.705) (26.400,14.943) (33.000,13.675) (39.600,12.798) (46.200,12.229) (52.800,11.648) (59.400,11.023) (66.000,10.673) (66.000,11.782) (59.400,12.254) (52.800,12.949) (46.200,13.526) (39.600,14.249) (33.000,15.216) (26.400,16.734) (19.800,18.545) (13.200,20.737) (6.600,25.012) (0.000,31.000)} -- cycle;
      \fill[abstractink,opacity=0.14] plot coordinates {(0.000,31.000) (6.600,26.508) (13.200,24.149) (19.800,22.599) (26.400,21.157) (33.000,19.958) (39.600,18.740) (46.200,17.738) (52.800,16.710) (59.400,15.886) (66.000,15.102) (66.000,16.149) (59.400,16.985) (52.800,17.885) (46.200,18.891) (39.600,19.955) (33.000,21.156) (26.400,22.426) (19.800,23.884) (13.200,25.421) (6.600,27.656) (0.000,31.000)} -- cycle;
      \fill[accent!80!abstractink,opacity=0.14] plot coordinates {(0.000,31.000) (6.600,29.650) (13.200,29.114) (19.800,28.848) (26.400,28.418) (33.000,28.260) (39.600,27.813) (46.200,27.593) (52.800,27.407) (59.400,27.151) (66.000,26.880) (66.000,28.054) (59.400,28.357) (52.800,28.567) (46.200,28.809) (39.600,29.083) (33.000,29.336) (26.400,29.558) (19.800,29.816) (13.200,30.102) (6.600,30.498) (0.000,31.000)} -- cycle;
      \draw[abstractink!65,densely dotted,line width=0.85pt] plot coordinates {(0.000,31.000) (6.600,24.085) (13.200,19.709) (19.800,17.694) (26.400,15.831) (33.000,14.471) (39.600,13.523) (46.200,12.896) (52.800,12.286) (59.400,11.627) (66.000,11.181)};
      \draw[abstractink,solid,line width=0.85pt] plot coordinates {(0.000,31.000) (6.600,27.142) (13.200,24.819) (19.800,23.271) (26.400,21.802) (33.000,20.546) (39.600,19.355) (46.200,18.312) (52.800,17.274) (59.400,16.433) (66.000,15.613)};
      \draw[accent!80!abstractink,densely dashed,line width=0.85pt] plot coordinates {(0.000,31.000) (6.600,30.126) (13.200,29.631) (19.800,29.351) (26.400,29.001) (33.000,28.822) (39.600,28.472) (46.200,28.227) (52.800,27.976) (59.400,27.774) (66.000,27.476)};
    \end{scope}
    \begin{scope}[shift={(91,0)}]
      \draw[abstractink!13,line width=0.45pt] (0,9.000) -- (66,9.000);
      \node[tick label,anchor=east] at (-1,9.000) {\(0\)};
      \draw[abstractink!13,line width=0.45pt] (0,14.500) -- (66,14.500);
      \node[tick label,anchor=east] at (-1,14.500) {\(0.5\)};
      \draw[abstractink!13,line width=0.45pt] (0,20.000) -- (66,20.000);
      \node[tick label,anchor=east] at (-1,20.000) {\(1\)};
      \draw[abstractink!13,line width=0.45pt] (0,25.500) -- (66,25.500);
      \node[tick label,anchor=east] at (-1,25.500) {\(1.5\)};
      \draw[abstractink!13,line width=0.45pt] (0,31.000) -- (66,31.000);
      \node[tick label,anchor=east] at (-1,31.000) {\(2\)};
      \draw[abstractink!60,line width=0.6pt] (0,31) -- (0,9) -- (66,9);
      \draw[abstractink!60,line width=0.6pt] (0.0,9) -- (0.0,7.8);
      \node[tick label,anchor=north] at (0.0,7.6) {0};
      \draw[abstractink!60,line width=0.6pt] (6.6,9) -- (6.6,7.8);
      \node[tick label,anchor=north] at (6.6,7.6) {1};
      \draw[abstractink!60,line width=0.6pt] (13.2,9) -- (13.2,7.8);
      \node[tick label,anchor=north] at (13.2,7.6) {2};
      \draw[abstractink!60,line width=0.6pt] (19.8,9) -- (19.8,7.8);
      \node[tick label,anchor=north] at (19.8,7.6) {3};
      \draw[abstractink!60,line width=0.6pt] (26.4,9) -- (26.4,7.8);
      \node[tick label,anchor=north] at (26.4,7.6) {4};
      \draw[abstractink!60,line width=0.6pt] (33.0,9) -- (33.0,7.8);
      \node[tick label,anchor=north] at (33.0,7.6) {5};
      \draw[abstractink!60,line width=0.6pt] (39.6,9) -- (39.6,7.8);
      \node[tick label,anchor=north] at (39.6,7.6) {6};
      \draw[abstractink!60,line width=0.6pt] (46.2,9) -- (46.2,7.8);
      \node[tick label,anchor=north] at (46.2,7.6) {7};
      \draw[abstractink!60,line width=0.6pt] (52.8,9) -- (52.8,7.8);
      \node[tick label,anchor=north] at (52.8,7.6) {8};
      \draw[abstractink!60,line width=0.6pt] (59.4,9) -- (59.4,7.8);
      \node[tick label,anchor=north] at (59.4,7.6) {9};
      \draw[abstractink!60,line width=0.6pt] (66.0,9) -- (66.0,7.8);
      \node[tick label,anchor=north] at (66.0,7.6) {10};
      \fill[abstractink!65,opacity=0.14] plot coordinates {(0.000,9.000) (6.600,13.246) (13.200,15.262) (19.800,17.291) (26.400,19.433) (33.000,21.243) (39.600,22.994) (46.200,24.446) (52.800,25.797) (59.400,26.913) (66.000,27.872) (66.000,30.357) (59.400,29.297) (52.800,28.245) (46.200,26.933) (39.600,25.512) (33.000,23.911) (26.400,21.934) (19.800,20.033) (13.200,18.075) (6.600,16.073) (0.000,9.000)} -- cycle;
      \fill[abstractink,opacity=0.14] plot coordinates {(0.000,9.000) (6.600,12.731) (13.200,14.685) (19.800,16.590) (26.400,18.685) (33.000,20.460) (39.600,22.082) (46.200,23.523) (52.800,24.699) (59.400,25.681) (66.000,26.806) (66.000,29.064) (59.400,27.797) (52.800,26.738) (46.200,25.574) (39.600,24.183) (33.000,22.694) (26.400,20.869) (19.800,18.896) (13.200,17.029) (6.600,15.252) (0.000,9.000)} -- cycle;
      \fill[accent!80!abstractink,opacity=0.14] plot coordinates {(0.000,9.000) (6.600,10.788) (13.200,11.848) (19.800,12.715) (26.400,13.468) (33.000,14.082) (39.600,14.670) (46.200,15.234) (52.800,15.734) (59.400,16.198) (66.000,16.660) (66.000,18.412) (59.400,17.929) (52.800,17.479) (46.200,16.912) (39.600,16.452) (33.000,15.862) (26.400,15.184) (19.800,14.437) (13.200,13.594) (6.600,11.933) (0.000,9.000)} -- cycle;
      \draw[abstractink!65,densely dotted,line width=0.85pt] plot coordinates {(0.000,9.000) (6.600,14.512) (13.200,16.514) (19.800,18.543) (26.400,20.558) (33.000,22.421) (39.600,24.164) (46.200,25.608) (52.800,26.885) (59.400,27.989) (66.000,29.008)};
      \draw[abstractink,solid,line width=0.85pt] plot coordinates {(0.000,9.000) (6.600,13.799) (13.200,15.703) (19.800,17.648) (26.400,19.628) (33.000,21.463) (39.600,23.055) (46.200,24.474) (52.800,25.620) (59.400,26.709) (66.000,27.839)};
      \draw[accent!80!abstractink,densely dashed,line width=0.85pt] plot coordinates {(0.000,9.000) (6.600,11.191) (13.200,12.560) (19.800,13.432) (26.400,14.173) (33.000,14.818) (39.600,15.409) (46.200,15.953) (52.800,16.458) (59.400,16.934) (66.000,17.388)};
    \end{scope}
  \end{scope}
  \node at (82.5,1.7) {Edit turn};
\end{tikzpicture}
  \caption{Stability under repeated Keep edits. Each source clip
    undergoes ten edits regardless of its original chain length. On both
    (a)~the five-second local-edit subset of MTVEdit-Bench (20 clips) and
    (b)~\mbox{MTVEdit-Bench-H3} (200 clips), MTVEdit stays closest to the
    turn-0 reference on both metrics at every turn from 1 to 10. Lines show
    means across clips. Shaded bands show pointwise 95\% bootstrap confidence
    intervals, using the same resampled clips for all three models.}
  \label{fig:keep-stability-trajectories}
\end{figure}
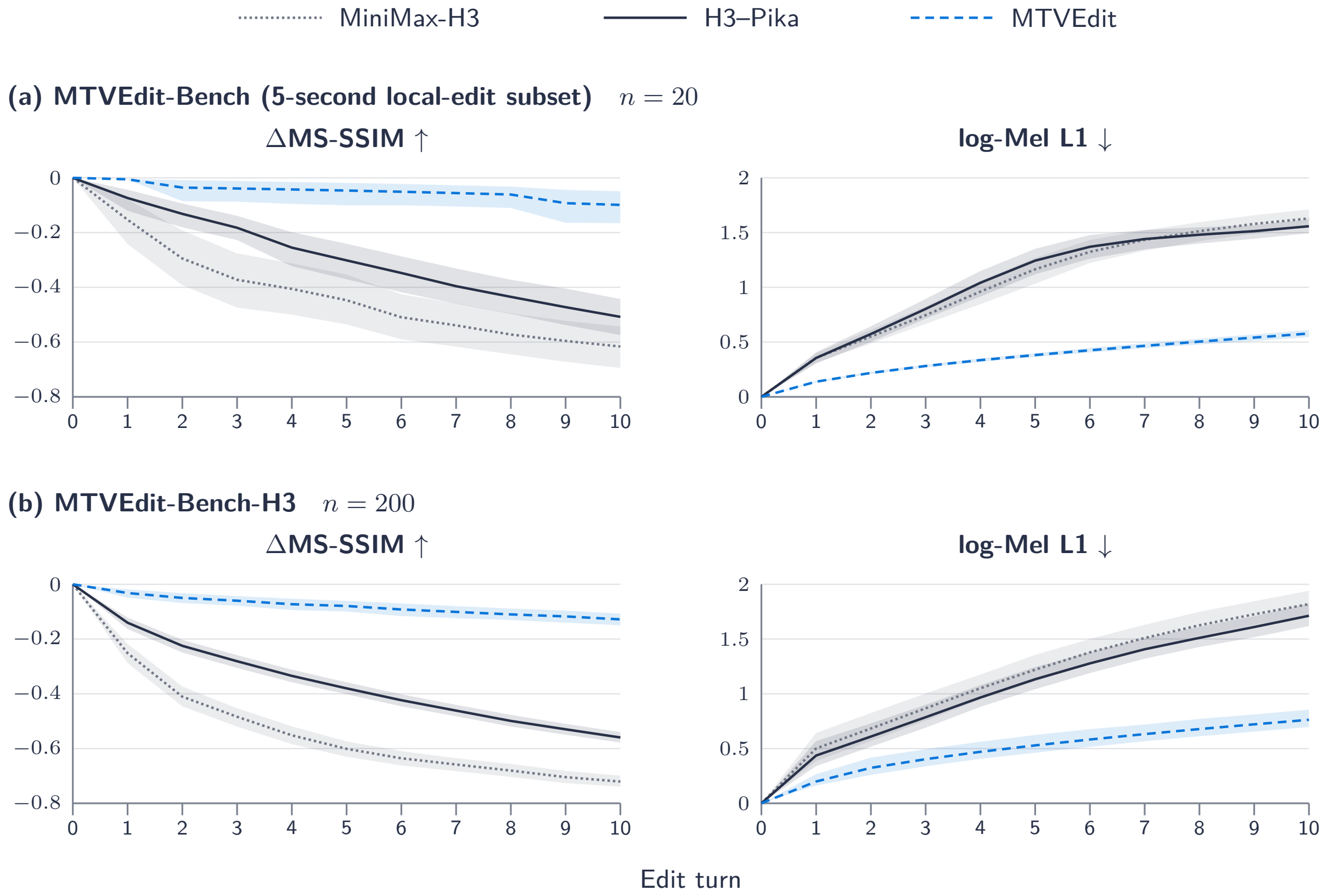

\begin{samepage}
On both benchmarks, mean visual similarity decreases and mean audio spectral
distance increases across the ten Keep edits for all three models.
Although MTVEdit was trained on five-turn rollouts, it remains closest to
the turn-0 reference on both visual and audio fidelity measures across all
ten consecutive Keep edits. At turn~10 on MTVEdit-Bench, mean \(\Delta\)MS-SSIM is
\(-0.099\) for MTVEdit (a mean MS-SSIM of \(0.901\)) and \(-0.508\) for
its direct baseline, H3--Pika. Mean log-Mel L1 is \(0.578\) for MTVEdit
and \(1.558\) for H3--Pika. On MTVEdit-Bench-H3, MTVEdit and H3--Pika
reach \(-0.128\) and \(-0.560\) on \(\Delta\)MS-SSIM, respectively, and
\(0.763\) and \(1.713\) on log-Mel L1. Both endpoint comparisons include
all source clips. A model that simply copies its input would achieve
perfect fidelity in Figure~\ref{fig:keep-stability-trajectories}. We
therefore interpret these results alongside the editing success rates
in Figure~\ref{fig:benchmark-trajectories}, where every turn requires
a change.\par
\end{samepage}

\section{Mitigating Degradation in Practice}
\label{sec:practical-considerations}
When rendered clips pass between turns, VAE reconstruction and MP4
transcoding can add to model-induced drift (Section~\ref{sec:degradation-sources}).
We test each process separately over ten rounds without applying any edits,
using all 350 source clips from MTVEdit-Bench and all 200 from MTVEdit-Bench-H3.
With access to the sampler, we can also use a mask to preserve unedited
regions during inference, even with direct latent handover.

\subsection{VAE Decoder Fine-Tuning}
\label{sec:vae-decoder-finetuning}
We fine-tune the MiniMax-H3 video and audio decoders and their input
projections separately, keeping the encoders and latent interfaces fixed.
Training uses source latents and latents from online multi-round
decode--re-encode rollouts.

\paragraph{Reconstruction evaluation.}
We compare the original and fine-tuned decoders over ten VAE round trips,
using the fixed encoders' posterior mode and passing reconstructed tensors
between rounds in memory. For MTVEdit-Bench, we center-crop and resize each
clip to 768p, using \(1344\times768\) for landscape or \(768\times1344\)
for portrait. Before each VAE encode, we repeat the final frame to pad
5-, 10-, and 15-second clips to 124, 243, and 362 frames, respectively.
After decoding, we trim each reconstruction to the original frame count
for scoring and for input to the next round. MTVEdit-Bench-H3 clips retain
their native 124 frames at \mbox{\(1344\times768\)}. We evaluate all
timestamp-aligned RGB frames and 32\,kHz stereo waveforms against the source,
weighting each clip equally. At each round, we compute PSNR from each
clip's mean squared error over all RGB frames, then average the resulting
PSNR values across clips.\footnote{LPIPS
uses AlexNet. SI-SDR is computed per channel with zero-mean signals. MR-STFT
uses five scales, and log-Mel L1 uses 128 Mel bands.}

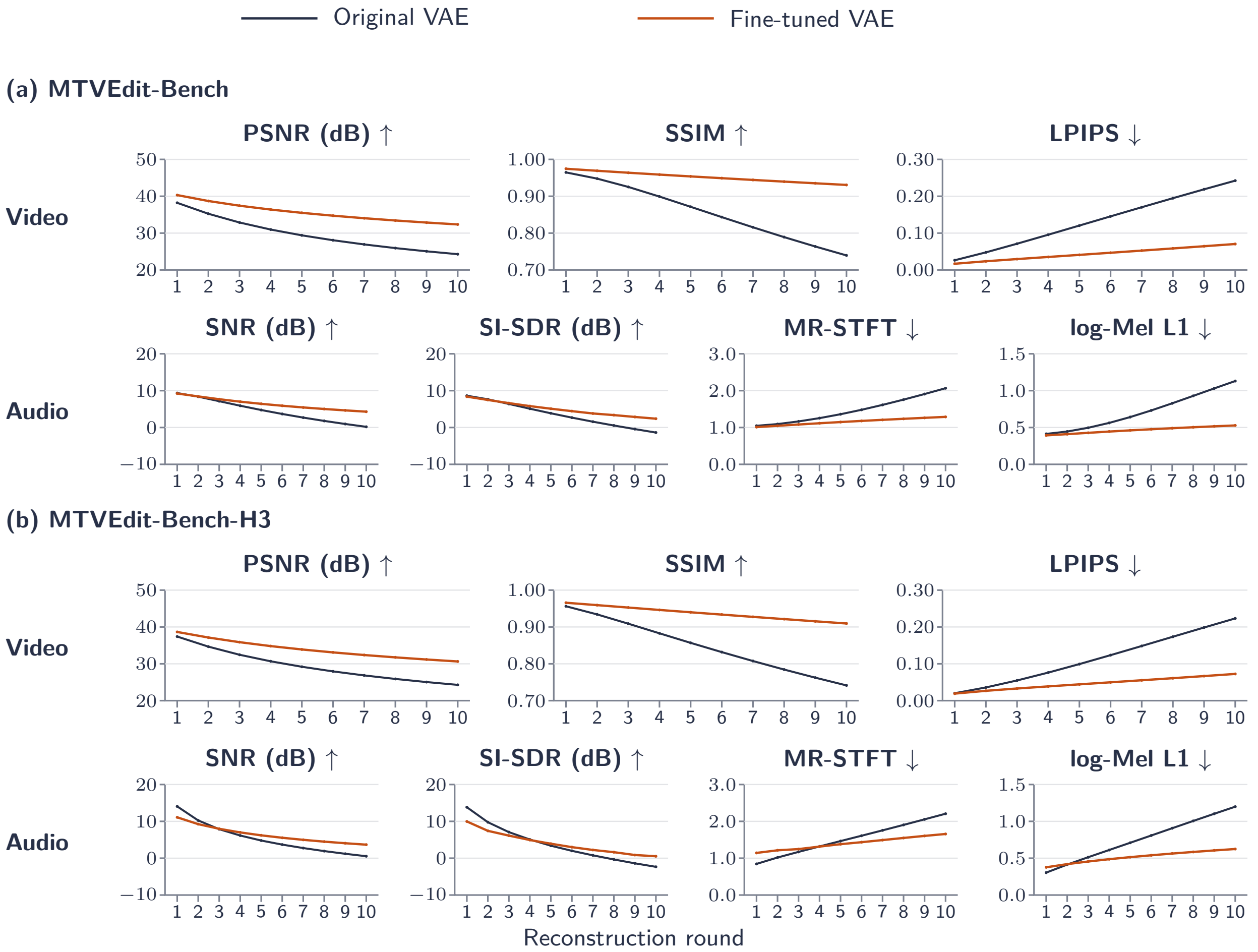
\begin{figure}[H]
  \centering
  \definecolor{tunedvae}{HTML}{C54F15}
  \begin{tikzpicture}[
    x=1mm,y=1mm,font=\sffamily\small,text=abstractink,
    comparison label/.style={font=\sffamily\small\bfseries,inner sep=0pt},
    tick label/.style={font=\sffamily\scriptsize,inner sep=0.4pt},
    axis line/.style={draw=abstractink!60,line width=0.6pt},
    grid line/.style={draw=abstractink!13,line width=0.45pt}
  ]
    \path[use as bounding box] (0,0) rectangle (165,126);
    \draw[abstractink,line width=0.85pt] (31,122) -- (41,122);
    \node[anchor=west,inner sep=0pt] at (43,122) {Original VAE};
    \draw[tunedvae,line width=0.85pt] (83,122) -- (93,122);
    \node[anchor=west,inner sep=0pt] at (95,122) {Fine-tuned VAE};
    \begin{scope}[shift={(0,56.5)}]
      \node[comparison label,anchor=west] at (0,56) {(a) MTVEdit-Bench};
      \node[comparison label,anchor=west] at (0,39.5) {Video};
      \node[comparison label,anchor=west] at (0,14) {Audio};
      \begin{scope}[shift={(21,32.5)}]
        \node[comparison label] at (20.0,17.7) {PSNR (dB) \(\uparrow\)};
        \draw[axis line] (0,14.5) -- (0,0) -- (40,0);
        \foreach \round in {1,...,10} {
          \pgfmathsetmacro{\roundx}{1.6+(40-3.2)*(\round-1)/9}
          \draw[axis line] (\roundx,0) -- (\roundx,-0.9);
          \node[tick label,anchor=north] at (\roundx,-1.1) {\round};
        }
        \draw[axis line] (0,0.000) -- (-0.7,0.000);
        \node[tick label,anchor=east] at (-0.85,0.000) {\(20\)};
        \draw[grid line] (0,4.833) -- (40,4.833);
        \draw[axis line] (0,4.833) -- (-0.7,4.833);
        \node[tick label,anchor=east] at (-0.85,4.833) {\(30\)};
        \draw[grid line] (0,9.667) -- (40,9.667);
        \draw[axis line] (0,9.667) -- (-0.7,9.667);
        \node[tick label,anchor=east] at (-0.85,9.667) {\(40\)};
        \draw[grid line] (0,14.500) -- (40,14.500);
        \draw[axis line] (0,14.500) -- (-0.7,14.500);
        \node[tick label,anchor=east] at (-0.85,14.500) {\(50\)};
        \draw[abstractink,line width=0.75pt] (1.600,8.804) -- (5.689,7.370) -- (9.778,6.223) -- (13.867,5.300) -- (17.956,4.539) -- (22.044,3.898) -- (26.133,3.347) -- (30.222,2.867) -- (34.311,2.444) -- (38.400,2.067);
        \fill[abstractink] (1.600,8.804) circle (0.54pt) (5.689,7.370) circle (0.54pt) (9.778,6.223) circle (0.54pt) (13.867,5.300) circle (0.54pt) (17.956,4.539) circle (0.54pt) (22.044,3.898) circle (0.54pt) (26.133,3.347) circle (0.54pt) (30.222,2.867) circle (0.54pt) (34.311,2.444) circle (0.54pt) (38.400,2.067) circle (0.54pt);
        \draw[tunedvae,line width=0.85pt] (1.600,9.821) -- (5.689,9.044) -- (9.778,8.427) -- (13.867,7.920) -- (17.956,7.490) -- (22.044,7.116) -- (26.133,6.785) -- (30.222,6.487) -- (34.311,6.217) -- (38.400,5.970);
        \fill[tunedvae] (1.600,9.821) circle (0.54pt) (5.689,9.044) circle (0.54pt) (9.778,8.427) circle (0.54pt) (13.867,7.920) circle (0.54pt) (17.956,7.490) circle (0.54pt) (22.044,7.116) circle (0.54pt) (26.133,6.785) circle (0.54pt) (30.222,6.487) circle (0.54pt) (34.311,6.217) circle (0.54pt) (38.400,5.970) circle (0.54pt);
      \end{scope}
      \begin{scope}[shift={(72,32.5)}]
        \node[comparison label] at (20.0,17.7) {SSIM \(\uparrow\)};
        \draw[axis line] (0,14.5) -- (0,0) -- (40,0);
        \foreach \round in {1,...,10} {
          \pgfmathsetmacro{\roundx}{1.6+(40-3.2)*(\round-1)/9}
          \draw[axis line] (\roundx,0) -- (\roundx,-0.9);
          \node[tick label,anchor=north] at (\roundx,-1.1) {\round};
        }
        \draw[axis line] (0,0.000) -- (-0.7,0.000);
        \node[tick label,anchor=east] at (-0.85,0.000) {\(0.70\)};
        \draw[grid line] (0,4.833) -- (40,4.833);
        \draw[axis line] (0,4.833) -- (-0.7,4.833);
        \node[tick label,anchor=east] at (-0.85,4.833) {\(0.80\)};
        \draw[grid line] (0,9.667) -- (40,9.667);
        \draw[axis line] (0,9.667) -- (-0.7,9.667);
        \node[tick label,anchor=east] at (-0.85,9.667) {\(0.90\)};
        \draw[grid line] (0,14.500) -- (40,14.500);
        \draw[axis line] (0,14.500) -- (-0.7,14.500);
        \node[tick label,anchor=east] at (-0.85,14.500) {\(1.00\)};
        \draw[abstractink,line width=0.75pt] (1.600,12.796) -- (5.689,11.981) -- (9.778,10.891) -- (13.867,9.625) -- (17.956,8.284) -- (22.044,6.930) -- (26.133,5.596) -- (30.222,4.306) -- (34.311,3.075) -- (38.400,1.906);
        \fill[abstractink] (1.600,12.796) circle (0.54pt) (5.689,11.981) circle (0.54pt) (9.778,10.891) circle (0.54pt) (13.867,9.625) circle (0.54pt) (17.956,8.284) circle (0.54pt) (22.044,6.930) circle (0.54pt) (26.133,5.596) circle (0.54pt) (30.222,4.306) circle (0.54pt) (34.311,3.075) circle (0.54pt) (38.400,1.906) circle (0.54pt);
        \draw[tunedvae,line width=0.85pt] (1.600,13.272) -- (5.689,13.009) -- (9.778,12.753) -- (13.867,12.508) -- (17.956,12.269) -- (22.044,12.037) -- (26.133,11.809) -- (30.222,11.587) -- (34.311,11.368) -- (38.400,11.152);
        \fill[tunedvae] (1.600,13.272) circle (0.54pt) (5.689,13.009) circle (0.54pt) (9.778,12.753) circle (0.54pt) (13.867,12.508) circle (0.54pt) (17.956,12.269) circle (0.54pt) (22.044,12.037) circle (0.54pt) (26.133,11.809) circle (0.54pt) (30.222,11.587) circle (0.54pt) (34.311,11.368) circle (0.54pt) (38.400,11.152) circle (0.54pt);
      \end{scope}
      \begin{scope}[shift={(123,32.5)}]
        \node[comparison label] at (20.0,17.7) {LPIPS \(\downarrow\)};
        \draw[axis line] (0,14.5) -- (0,0) -- (40,0);
        \foreach \round in {1,...,10} {
          \pgfmathsetmacro{\roundx}{1.6+(40-3.2)*(\round-1)/9}
          \draw[axis line] (\roundx,0) -- (\roundx,-0.9);
          \node[tick label,anchor=north] at (\roundx,-1.1) {\round};
        }
        \draw[axis line] (0,0.000) -- (-0.7,0.000);
        \node[tick label,anchor=east] at (-0.85,0.000) {\(0.00\)};
        \draw[grid line] (0,4.833) -- (40,4.833);
        \draw[axis line] (0,4.833) -- (-0.7,4.833);
        \node[tick label,anchor=east] at (-0.85,4.833) {\(0.10\)};
        \draw[grid line] (0,9.667) -- (40,9.667);
        \draw[axis line] (0,9.667) -- (-0.7,9.667);
        \node[tick label,anchor=east] at (-0.85,9.667) {\(0.20\)};
        \draw[grid line] (0,14.500) -- (40,14.500);
        \draw[axis line] (0,14.500) -- (-0.7,14.500);
        \node[tick label,anchor=east] at (-0.85,14.500) {\(0.30\)};
        \draw[abstractink,line width=0.75pt] (1.600,1.272) -- (5.689,2.305) -- (9.778,3.440) -- (13.867,4.621) -- (17.956,5.823) -- (22.044,7.029) -- (26.133,8.227) -- (30.222,9.412) -- (34.311,10.576) -- (38.400,11.713);
        \fill[abstractink] (1.600,1.272) circle (0.54pt) (5.689,2.305) circle (0.54pt) (9.778,3.440) circle (0.54pt) (13.867,4.621) circle (0.54pt) (17.956,5.823) circle (0.54pt) (22.044,7.029) circle (0.54pt) (26.133,8.227) circle (0.54pt) (30.222,9.412) circle (0.54pt) (34.311,10.576) circle (0.54pt) (38.400,11.713) circle (0.54pt);
        \draw[tunedvae,line width=0.85pt] (1.600,0.812) -- (5.689,1.140) -- (9.778,1.427) -- (13.867,1.703) -- (17.956,1.978) -- (22.044,2.256) -- (26.133,2.537) -- (30.222,2.822) -- (34.311,3.111) -- (38.400,3.404);
        \fill[tunedvae] (1.600,0.812) circle (0.54pt) (5.689,1.140) circle (0.54pt) (9.778,1.427) circle (0.54pt) (13.867,1.703) circle (0.54pt) (17.956,1.978) circle (0.54pt) (22.044,2.256) circle (0.54pt) (26.133,2.537) circle (0.54pt) (30.222,2.822) circle (0.54pt) (34.311,3.111) circle (0.54pt) (38.400,3.404) circle (0.54pt);
      \end{scope}
      \begin{scope}[shift={(21,7)}]
        \node[comparison label] at (14.0,17.7) {SNR (dB) \(\uparrow\)};
        \draw[axis line] (0,14.5) -- (0,0) -- (28,0);
        \foreach \round in {1,...,10} {
          \pgfmathsetmacro{\roundx}{1.6+(28-3.2)*(\round-1)/9}
          \draw[axis line] (\roundx,0) -- (\roundx,-0.9);
          \node[tick label,anchor=north] at (\roundx,-1.1) {\round};
        }
        \draw[axis line] (0,0.000) -- (-0.7,0.000);
        \node[tick label,anchor=east] at (-0.85,0.000) {\(-10\)};
        \draw[grid line] (0,4.833) -- (28,4.833);
        \draw[axis line] (0,4.833) -- (-0.7,4.833);
        \node[tick label,anchor=east] at (-0.85,4.833) {\(0\)};
        \draw[grid line] (0,9.667) -- (28,9.667);
        \draw[axis line] (0,9.667) -- (-0.7,9.667);
        \node[tick label,anchor=east] at (-0.85,9.667) {\(10\)};
        \draw[grid line] (0,14.500) -- (28,14.500);
        \draw[axis line] (0,14.500) -- (-0.7,14.500);
        \node[tick label,anchor=east] at (-0.85,14.500) {\(20\)};
        \draw[abstractink,line width=0.75pt] (1.600,9.351) -- (4.356,8.877) -- (7.111,8.283) -- (9.867,7.687) -- (12.622,7.126) -- (15.378,6.608) -- (18.133,6.132) -- (20.889,5.696) -- (23.644,5.294) -- (26.400,4.922);
        \fill[abstractink] (1.600,9.351) circle (0.54pt) (4.356,8.877) circle (0.54pt) (7.111,8.283) circle (0.54pt) (9.867,7.687) circle (0.54pt) (12.622,7.126) circle (0.54pt) (15.378,6.608) circle (0.54pt) (18.133,6.132) circle (0.54pt) (20.889,5.696) circle (0.54pt) (23.644,5.294) circle (0.54pt) (26.400,4.922) circle (0.54pt);
        \draw[tunedvae,line width=0.85pt] (1.600,9.289) -- (4.356,8.910) -- (7.111,8.542) -- (9.867,8.219) -- (12.622,7.936) -- (15.378,7.686) -- (18.133,7.462) -- (20.889,7.260) -- (23.644,7.077) -- (26.400,6.909);
        \fill[tunedvae] (1.600,9.289) circle (0.54pt) (4.356,8.910) circle (0.54pt) (7.111,8.542) circle (0.54pt) (9.867,8.219) circle (0.54pt) (12.622,7.936) circle (0.54pt) (15.378,7.686) circle (0.54pt) (18.133,7.462) circle (0.54pt) (20.889,7.260) circle (0.54pt) (23.644,7.077) circle (0.54pt) (26.400,6.909) circle (0.54pt);
      \end{scope}
      \begin{scope}[shift={(59,7)}]
        \node[comparison label] at (14.0,17.7) {SI-SDR (dB) \(\uparrow\)};
        \draw[axis line] (0,14.5) -- (0,0) -- (28,0);
        \foreach \round in {1,...,10} {
          \pgfmathsetmacro{\roundx}{1.6+(28-3.2)*(\round-1)/9}
          \draw[axis line] (\roundx,0) -- (\roundx,-0.9);
          \node[tick label,anchor=north] at (\roundx,-1.1) {\round};
        }
        \draw[axis line] (0,0.000) -- (-0.7,0.000);
        \node[tick label,anchor=east] at (-0.85,0.000) {\(-10\)};
        \draw[grid line] (0,4.833) -- (28,4.833);
        \draw[axis line] (0,4.833) -- (-0.7,4.833);
        \node[tick label,anchor=east] at (-0.85,4.833) {\(0\)};
        \draw[grid line] (0,9.667) -- (28,9.667);
        \draw[axis line] (0,9.667) -- (-0.7,9.667);
        \node[tick label,anchor=east] at (-0.85,9.667) {\(10\)};
        \draw[grid line] (0,14.500) -- (28,14.500);
        \draw[axis line] (0,14.500) -- (-0.7,14.500);
        \node[tick label,anchor=east] at (-0.85,14.500) {\(20\)};
        \draw[abstractink,line width=0.75pt] (1.600,9.001) -- (4.356,8.532) -- (7.111,7.922) -- (9.867,7.298) -- (12.622,6.695) -- (15.378,6.128) -- (18.133,5.594) -- (20.889,5.094) -- (23.644,4.623) -- (26.400,4.169);
        \fill[abstractink] (1.600,9.001) circle (0.54pt) (4.356,8.532) circle (0.54pt) (7.111,7.922) circle (0.54pt) (9.867,7.298) circle (0.54pt) (12.622,6.695) circle (0.54pt) (15.378,6.128) circle (0.54pt) (18.133,5.594) circle (0.54pt) (20.889,5.094) circle (0.54pt) (23.644,4.623) circle (0.54pt) (26.400,4.169) circle (0.54pt);
        \draw[tunedvae,line width=0.85pt] (1.600,8.880) -- (4.356,8.444) -- (7.111,8.031) -- (9.867,7.638) -- (12.622,7.296) -- (15.378,6.977) -- (18.133,6.672) -- (20.889,6.459) -- (23.644,6.217) -- (26.400,5.989);
        \fill[tunedvae] (1.600,8.880) circle (0.54pt) (4.356,8.444) circle (0.54pt) (7.111,8.031) circle (0.54pt) (9.867,7.638) circle (0.54pt) (12.622,7.296) circle (0.54pt) (15.378,6.977) circle (0.54pt) (18.133,6.672) circle (0.54pt) (20.889,6.459) circle (0.54pt) (23.644,6.217) circle (0.54pt) (26.400,5.989) circle (0.54pt);
      \end{scope}
      \begin{scope}[shift={(97,7)}]
        \node[comparison label] at (14.0,17.7) {MR-STFT \(\downarrow\)};
        \draw[axis line] (0,14.5) -- (0,0) -- (28,0);
        \foreach \round in {1,...,10} {
          \pgfmathsetmacro{\roundx}{1.6+(28-3.2)*(\round-1)/9}
          \draw[axis line] (\roundx,0) -- (\roundx,-0.9);
          \node[tick label,anchor=north] at (\roundx,-1.1) {\round};
        }
        \draw[axis line] (0,0.000) -- (-0.7,0.000);
        \node[tick label,anchor=east] at (-0.85,0.000) {\(0.0\)};
        \draw[grid line] (0,4.833) -- (28,4.833);
        \draw[axis line] (0,4.833) -- (-0.7,4.833);
        \node[tick label,anchor=east] at (-0.85,4.833) {\(1.0\)};
        \draw[grid line] (0,9.667) -- (28,9.667);
        \draw[axis line] (0,9.667) -- (-0.7,9.667);
        \node[tick label,anchor=east] at (-0.85,9.667) {\(2.0\)};
        \draw[grid line] (0,14.500) -- (28,14.500);
        \draw[axis line] (0,14.500) -- (-0.7,14.500);
        \node[tick label,anchor=east] at (-0.85,14.500) {\(3.0\)};
        \draw[abstractink,line width=0.75pt] (1.600,5.057) -- (4.356,5.282) -- (7.111,5.629) -- (9.867,6.062) -- (12.622,6.573) -- (15.378,7.155) -- (18.133,7.798) -- (20.889,8.489) -- (23.644,9.221) -- (26.400,9.986);
        \fill[abstractink] (1.600,5.057) circle (0.54pt) (4.356,5.282) circle (0.54pt) (7.111,5.629) circle (0.54pt) (9.867,6.062) circle (0.54pt) (12.622,6.573) circle (0.54pt) (15.378,7.155) circle (0.54pt) (18.133,7.798) circle (0.54pt) (20.889,8.489) circle (0.54pt) (23.644,9.221) circle (0.54pt) (26.400,9.986) circle (0.54pt);
        \draw[tunedvae,line width=0.85pt] (1.600,4.887) -- (4.356,5.055) -- (7.111,5.225) -- (9.867,5.390) -- (12.622,5.547) -- (15.378,5.696) -- (18.133,5.837) -- (20.889,5.972) -- (23.644,6.101) -- (26.400,6.225);
        \fill[tunedvae] (1.600,4.887) circle (0.54pt) (4.356,5.055) circle (0.54pt) (7.111,5.225) circle (0.54pt) (9.867,5.390) circle (0.54pt) (12.622,5.547) circle (0.54pt) (15.378,5.696) circle (0.54pt) (18.133,5.837) circle (0.54pt) (20.889,5.972) circle (0.54pt) (23.644,6.101) circle (0.54pt) (26.400,6.225) circle (0.54pt);
      \end{scope}
      \begin{scope}[shift={(135,7)}]
        \node[comparison label] at (14.0,17.7) {log-Mel L1 \(\downarrow\)};
        \draw[axis line] (0,14.5) -- (0,0) -- (28,0);
        \foreach \round in {1,...,10} {
          \pgfmathsetmacro{\roundx}{1.6+(28-3.2)*(\round-1)/9}
          \draw[axis line] (\roundx,0) -- (\roundx,-0.9);
          \node[tick label,anchor=north] at (\roundx,-1.1) {\round};
        }
        \draw[axis line] (0,0.000) -- (-0.7,0.000);
        \node[tick label,anchor=east] at (-0.85,0.000) {\(0.0\)};
        \draw[grid line] (0,4.833) -- (28,4.833);
        \draw[axis line] (0,4.833) -- (-0.7,4.833);
        \node[tick label,anchor=east] at (-0.85,4.833) {\(0.5\)};
        \draw[grid line] (0,9.667) -- (28,9.667);
        \draw[axis line] (0,9.667) -- (-0.7,9.667);
        \node[tick label,anchor=east] at (-0.85,9.667) {\(1.0\)};
        \draw[grid line] (0,14.500) -- (28,14.500);
        \draw[axis line] (0,14.500) -- (-0.7,14.500);
        \node[tick label,anchor=east] at (-0.85,14.500) {\(1.5\)};
        \draw[abstractink,line width=0.75pt] (1.600,3.993) -- (4.356,4.304) -- (7.111,4.797) -- (9.867,5.436) -- (12.622,6.201) -- (15.378,7.068) -- (18.133,8.006) -- (20.889,8.979) -- (23.644,9.959) -- (26.400,10.928);
        \fill[abstractink] (1.600,3.993) circle (0.54pt) (4.356,4.304) circle (0.54pt) (7.111,4.797) circle (0.54pt) (9.867,5.436) circle (0.54pt) (12.622,6.201) circle (0.54pt) (15.378,7.068) circle (0.54pt) (18.133,8.006) circle (0.54pt) (20.889,8.979) circle (0.54pt) (23.644,9.959) circle (0.54pt) (26.400,10.928) circle (0.54pt);
        \draw[tunedvae,line width=0.85pt] (1.600,3.799) -- (4.356,3.961) -- (7.111,4.134) -- (9.867,4.301) -- (12.622,4.457) -- (15.378,4.602) -- (18.133,4.739) -- (20.889,4.866) -- (23.644,4.986) -- (26.400,5.101);
        \fill[tunedvae] (1.600,3.799) circle (0.54pt) (4.356,3.961) circle (0.54pt) (7.111,4.134) circle (0.54pt) (9.867,4.301) circle (0.54pt) (12.622,4.457) circle (0.54pt) (15.378,4.602) circle (0.54pt) (18.133,4.739) circle (0.54pt) (20.889,4.866) circle (0.54pt) (23.644,4.986) circle (0.54pt) (26.400,5.101) circle (0.54pt);
      \end{scope}
    \end{scope}
    \begin{scope}[shift={(0,0)}]
      \node[comparison label,anchor=west] at (0,56) {(b) MTVEdit-Bench-H3};
      \node[comparison label,anchor=west] at (0,39.5) {Video};
      \node[comparison label,anchor=west] at (0,14) {Audio};
      \begin{scope}[shift={(21,32.5)}]
        \node[comparison label] at (20.0,17.7) {PSNR (dB) \(\uparrow\)};
        \draw[axis line] (0,14.5) -- (0,0) -- (40,0);
        \foreach \round in {1,...,10} {
          \pgfmathsetmacro{\roundx}{1.6+(40-3.2)*(\round-1)/9}
          \draw[axis line] (\roundx,0) -- (\roundx,-0.9);
          \node[tick label,anchor=north] at (\roundx,-1.1) {\round};
        }
        \draw[axis line] (0,0.000) -- (-0.7,0.000);
        \node[tick label,anchor=east] at (-0.85,0.000) {\(20\)};
        \draw[grid line] (0,4.833) -- (40,4.833);
        \draw[axis line] (0,4.833) -- (-0.7,4.833);
        \node[tick label,anchor=east] at (-0.85,4.833) {\(30\)};
        \draw[grid line] (0,9.667) -- (40,9.667);
        \draw[axis line] (0,9.667) -- (-0.7,9.667);
        \node[tick label,anchor=east] at (-0.85,9.667) {\(40\)};
        \draw[grid line] (0,14.500) -- (40,14.500);
        \draw[axis line] (0,14.500) -- (-0.7,14.500);
        \node[tick label,anchor=east] at (-0.85,14.500) {\(50\)};
        \draw[abstractink,line width=0.75pt] (1.600,8.409) -- (5.689,7.087) -- (9.778,6.022) -- (13.867,5.161) -- (17.956,4.446) -- (22.044,3.838) -- (26.133,3.311) -- (30.222,2.849) -- (34.311,2.439) -- (38.400,2.071);
        \fill[abstractink] (1.600,8.409) circle (0.54pt) (5.689,7.087) circle (0.54pt) (9.778,6.022) circle (0.54pt) (13.867,5.161) circle (0.54pt) (17.956,4.446) circle (0.54pt) (22.044,3.838) circle (0.54pt) (26.133,3.311) circle (0.54pt) (30.222,2.849) circle (0.54pt) (34.311,2.439) circle (0.54pt) (38.400,2.071) circle (0.54pt);
        \draw[tunedvae,line width=0.85pt] (1.600,9.011) -- (5.689,8.282) -- (9.778,7.671) -- (13.867,7.156) -- (17.956,6.715) -- (22.044,6.329) -- (26.133,5.986) -- (30.222,5.678) -- (34.311,5.398) -- (38.400,5.142);
        \fill[tunedvae] (1.600,9.011) circle (0.54pt) (5.689,8.282) circle (0.54pt) (9.778,7.671) circle (0.54pt) (13.867,7.156) circle (0.54pt) (17.956,6.715) circle (0.54pt) (22.044,6.329) circle (0.54pt) (26.133,5.986) circle (0.54pt) (30.222,5.678) circle (0.54pt) (34.311,5.398) circle (0.54pt) (38.400,5.142) circle (0.54pt);
      \end{scope}
      \begin{scope}[shift={(72,32.5)}]
        \node[comparison label] at (20.0,17.7) {SSIM \(\uparrow\)};
        \draw[axis line] (0,14.5) -- (0,0) -- (40,0);
        \foreach \round in {1,...,10} {
          \pgfmathsetmacro{\roundx}{1.6+(40-3.2)*(\round-1)/9}
          \draw[axis line] (\roundx,0) -- (\roundx,-0.9);
          \node[tick label,anchor=north] at (\roundx,-1.1) {\round};
        }
        \draw[axis line] (0,0.000) -- (-0.7,0.000);
        \node[tick label,anchor=east] at (-0.85,0.000) {\(0.70\)};
        \draw[grid line] (0,4.833) -- (40,4.833);
        \draw[axis line] (0,4.833) -- (-0.7,4.833);
        \node[tick label,anchor=east] at (-0.85,4.833) {\(0.80\)};
        \draw[grid line] (0,9.667) -- (40,9.667);
        \draw[axis line] (0,9.667) -- (-0.7,9.667);
        \node[tick label,anchor=east] at (-0.85,9.667) {\(0.90\)};
        \draw[grid line] (0,14.500) -- (40,14.500);
        \draw[axis line] (0,14.500) -- (-0.7,14.500);
        \node[tick label,anchor=east] at (-0.85,14.500) {\(1.00\)};
        \draw[abstractink,line width=0.75pt] (1.600,12.383) -- (5.689,11.314) -- (9.778,10.096) -- (13.867,8.834) -- (17.956,7.581) -- (22.044,6.367) -- (26.133,5.198) -- (30.222,4.079) -- (34.311,3.015) -- (38.400,2.001);
        \fill[abstractink] (1.600,12.383) circle (0.54pt) (5.689,11.314) circle (0.54pt) (9.778,10.096) circle (0.54pt) (13.867,8.834) circle (0.54pt) (17.956,7.581) circle (0.54pt) (22.044,6.367) circle (0.54pt) (26.133,5.198) circle (0.54pt) (30.222,4.079) circle (0.54pt) (34.311,3.015) circle (0.54pt) (38.400,2.001) circle (0.54pt);
        \draw[tunedvae,line width=0.85pt] (1.600,12.844) -- (5.689,12.530) -- (9.778,12.213) -- (13.867,11.900) -- (17.956,11.593) -- (22.044,11.290) -- (26.133,10.992) -- (30.222,10.699) -- (34.311,10.409) -- (38.400,10.124);
        \fill[tunedvae] (1.600,12.844) circle (0.54pt) (5.689,12.530) circle (0.54pt) (9.778,12.213) circle (0.54pt) (13.867,11.900) circle (0.54pt) (17.956,11.593) circle (0.54pt) (22.044,11.290) circle (0.54pt) (26.133,10.992) circle (0.54pt) (30.222,10.699) circle (0.54pt) (34.311,10.409) circle (0.54pt) (38.400,10.124) circle (0.54pt);
      \end{scope}
      \begin{scope}[shift={(123,32.5)}]
        \node[comparison label] at (20.0,17.7) {LPIPS \(\downarrow\)};
        \draw[axis line] (0,14.5) -- (0,0) -- (40,0);
        \foreach \round in {1,...,10} {
          \pgfmathsetmacro{\roundx}{1.6+(40-3.2)*(\round-1)/9}
          \draw[axis line] (\roundx,0) -- (\roundx,-0.9);
          \node[tick label,anchor=north] at (\roundx,-1.1) {\round};
        }
        \draw[axis line] (0,0.000) -- (-0.7,0.000);
        \node[tick label,anchor=east] at (-0.85,0.000) {\(0.00\)};
        \draw[grid line] (0,4.833) -- (40,4.833);
        \draw[axis line] (0,4.833) -- (-0.7,4.833);
        \node[tick label,anchor=east] at (-0.85,4.833) {\(0.10\)};
        \draw[grid line] (0,9.667) -- (40,9.667);
        \draw[axis line] (0,9.667) -- (-0.7,9.667);
        \node[tick label,anchor=east] at (-0.85,9.667) {\(0.20\)};
        \draw[grid line] (0,14.500) -- (40,14.500);
        \draw[axis line] (0,14.500) -- (-0.7,14.500);
        \node[tick label,anchor=east] at (-0.85,14.500) {\(0.30\)};
        \draw[abstractink,line width=0.75pt] (1.600,0.974) -- (5.689,1.733) -- (9.778,2.649) -- (13.867,3.681) -- (17.956,4.797) -- (22.044,5.968) -- (26.133,7.170) -- (30.222,8.385) -- (34.311,9.595) -- (38.400,10.789);
        \fill[abstractink] (1.600,0.974) circle (0.54pt) (5.689,1.733) circle (0.54pt) (9.778,2.649) circle (0.54pt) (13.867,3.681) circle (0.54pt) (17.956,4.797) circle (0.54pt) (22.044,5.968) circle (0.54pt) (26.133,7.170) circle (0.54pt) (30.222,8.385) circle (0.54pt) (34.311,9.595) circle (0.54pt) (38.400,10.789) circle (0.54pt);
        \draw[tunedvae,line width=0.85pt] (1.600,0.923) -- (5.689,1.291) -- (9.778,1.594) -- (13.867,1.871) -- (17.956,2.140) -- (22.044,2.407) -- (26.133,2.676) -- (30.222,2.948) -- (34.311,3.225) -- (38.400,3.506);
        \fill[tunedvae] (1.600,0.923) circle (0.54pt) (5.689,1.291) circle (0.54pt) (9.778,1.594) circle (0.54pt) (13.867,1.871) circle (0.54pt) (17.956,2.140) circle (0.54pt) (22.044,2.407) circle (0.54pt) (26.133,2.676) circle (0.54pt) (30.222,2.948) circle (0.54pt) (34.311,3.225) circle (0.54pt) (38.400,3.506) circle (0.54pt);
      \end{scope}
      \begin{scope}[shift={(21,7)}]
        \node[comparison label] at (14.0,17.7) {SNR (dB) \(\uparrow\)};
        \draw[axis line] (0,14.5) -- (0,0) -- (28,0);
        \foreach \round in {1,...,10} {
          \pgfmathsetmacro{\roundx}{1.6+(28-3.2)*(\round-1)/9}
          \draw[axis line] (\roundx,0) -- (\roundx,-0.9);
          \node[tick label,anchor=north] at (\roundx,-1.1) {\round};
        }
        \draw[axis line] (0,0.000) -- (-0.7,0.000);
        \node[tick label,anchor=east] at (-0.85,0.000) {\(-10\)};
        \draw[grid line] (0,4.833) -- (28,4.833);
        \draw[axis line] (0,4.833) -- (-0.7,4.833);
        \node[tick label,anchor=east] at (-0.85,4.833) {\(0\)};
        \draw[grid line] (0,9.667) -- (28,9.667);
        \draw[axis line] (0,9.667) -- (-0.7,9.667);
        \node[tick label,anchor=east] at (-0.85,9.667) {\(10\)};
        \draw[grid line] (0,14.500) -- (28,14.500);
        \draw[axis line] (0,14.500) -- (-0.7,14.500);
        \node[tick label,anchor=east] at (-0.85,14.500) {\(20\)};
        \draw[abstractink,line width=0.75pt] (1.600,11.628) -- (4.356,9.786) -- (7.111,8.637) -- (9.867,7.808) -- (12.622,7.150) -- (15.378,6.617) -- (18.133,6.165) -- (20.889,5.767) -- (23.644,5.413) -- (26.400,5.094);
        \fill[abstractink] (1.600,11.628) circle (0.54pt) (4.356,9.786) circle (0.54pt) (7.111,8.637) circle (0.54pt) (9.867,7.808) circle (0.54pt) (12.622,7.150) circle (0.54pt) (15.378,6.617) circle (0.54pt) (18.133,6.165) circle (0.54pt) (20.889,5.767) circle (0.54pt) (23.644,5.413) circle (0.54pt) (26.400,5.094) circle (0.54pt);
        \draw[tunedvae,line width=0.85pt] (1.600,10.196) -- (4.356,9.301) -- (7.111,8.690) -- (9.867,8.214) -- (12.622,7.831) -- (15.378,7.515) -- (18.133,7.243) -- (20.889,7.005) -- (23.644,6.796) -- (26.400,6.609);
        \fill[tunedvae] (1.600,10.196) circle (0.54pt) (4.356,9.301) circle (0.54pt) (7.111,8.690) circle (0.54pt) (9.867,8.214) circle (0.54pt) (12.622,7.831) circle (0.54pt) (15.378,7.515) circle (0.54pt) (18.133,7.243) circle (0.54pt) (20.889,7.005) circle (0.54pt) (23.644,6.796) circle (0.54pt) (26.400,6.609) circle (0.54pt);
      \end{scope}
      \begin{scope}[shift={(59,7)}]
        \node[comparison label] at (14.0,17.7) {SI-SDR (dB) \(\uparrow\)};
        \draw[axis line] (0,14.5) -- (0,0) -- (28,0);
        \foreach \round in {1,...,10} {
          \pgfmathsetmacro{\roundx}{1.6+(28-3.2)*(\round-1)/9}
          \draw[axis line] (\roundx,0) -- (\roundx,-0.9);
          \node[tick label,anchor=north] at (\roundx,-1.1) {\round};
        }
        \draw[axis line] (0,0.000) -- (-0.7,0.000);
        \node[tick label,anchor=east] at (-0.85,0.000) {\(-10\)};
        \draw[grid line] (0,4.833) -- (28,4.833);
        \draw[axis line] (0,4.833) -- (-0.7,4.833);
        \node[tick label,anchor=east] at (-0.85,4.833) {\(0\)};
        \draw[grid line] (0,9.667) -- (28,9.667);
        \draw[axis line] (0,9.667) -- (-0.7,9.667);
        \node[tick label,anchor=east] at (-0.85,9.667) {\(10\)};
        \draw[grid line] (0,14.500) -- (28,14.500);
        \draw[axis line] (0,14.500) -- (-0.7,14.500);
        \node[tick label,anchor=east] at (-0.85,14.500) {\(20\)};
        \draw[abstractink,line width=0.75pt] (1.600,11.521) -- (4.356,9.555) -- (7.111,8.254) -- (9.867,7.284) -- (12.622,6.473) -- (15.378,5.800) -- (18.133,5.210) -- (20.889,4.667) -- (23.644,4.162) -- (26.400,3.702);
        \fill[abstractink] (1.600,11.521) circle (0.54pt) (4.356,9.555) circle (0.54pt) (7.111,8.254) circle (0.54pt) (9.867,7.284) circle (0.54pt) (12.622,6.473) circle (0.54pt) (15.378,5.800) circle (0.54pt) (18.133,5.210) circle (0.54pt) (20.889,4.667) circle (0.54pt) (23.644,4.162) circle (0.54pt) (26.400,3.702) circle (0.54pt);
        \draw[tunedvae,line width=0.85pt] (1.600,9.653) -- (4.356,8.422) -- (7.111,7.798) -- (9.867,7.219) -- (12.622,6.733) -- (15.378,6.284) -- (18.133,5.915) -- (20.889,5.623) -- (23.644,5.252) -- (26.400,5.090);
        \fill[tunedvae] (1.600,9.653) circle (0.54pt) (4.356,8.422) circle (0.54pt) (7.111,7.798) circle (0.54pt) (9.867,7.219) circle (0.54pt) (12.622,6.733) circle (0.54pt) (15.378,6.284) circle (0.54pt) (18.133,5.915) circle (0.54pt) (20.889,5.623) circle (0.54pt) (23.644,5.252) circle (0.54pt) (26.400,5.090) circle (0.54pt);
      \end{scope}
      \begin{scope}[shift={(97,7)}]
        \node[comparison label] at (14.0,17.7) {MR-STFT \(\downarrow\)};
        \draw[axis line] (0,14.5) -- (0,0) -- (28,0);
        \foreach \round in {1,...,10} {
          \pgfmathsetmacro{\roundx}{1.6+(28-3.2)*(\round-1)/9}
          \draw[axis line] (\roundx,0) -- (\roundx,-0.9);
          \node[tick label,anchor=north] at (\roundx,-1.1) {\round};
        }
        \draw[axis line] (0,0.000) -- (-0.7,0.000);
        \node[tick label,anchor=east] at (-0.85,0.000) {\(0.0\)};
        \draw[grid line] (0,4.833) -- (28,4.833);
        \draw[axis line] (0,4.833) -- (-0.7,4.833);
        \node[tick label,anchor=east] at (-0.85,4.833) {\(1.0\)};
        \draw[grid line] (0,9.667) -- (28,9.667);
        \draw[axis line] (0,9.667) -- (-0.7,9.667);
        \node[tick label,anchor=east] at (-0.85,9.667) {\(2.0\)};
        \draw[grid line] (0,14.500) -- (28,14.500);
        \draw[axis line] (0,14.500) -- (-0.7,14.500);
        \node[tick label,anchor=east] at (-0.85,14.500) {\(3.0\)};
        \draw[abstractink,line width=0.75pt] (1.600,4.084) -- (4.356,4.923) -- (7.111,5.661) -- (9.867,6.375) -- (12.622,7.080) -- (15.378,7.781) -- (18.133,8.485) -- (20.889,9.201) -- (23.644,9.930) -- (26.400,10.667);
        \fill[abstractink] (1.600,4.084) circle (0.54pt) (4.356,4.923) circle (0.54pt) (7.111,5.661) circle (0.54pt) (9.867,6.375) circle (0.54pt) (12.622,7.080) circle (0.54pt) (15.378,7.781) circle (0.54pt) (18.133,8.485) circle (0.54pt) (20.889,9.201) circle (0.54pt) (23.644,9.930) circle (0.54pt) (26.400,10.667) circle (0.54pt);
        \draw[tunedvae,line width=0.85pt] (1.600,5.527) -- (4.356,5.870) -- (7.111,6.028) -- (9.867,6.357) -- (12.622,6.672) -- (15.378,6.934) -- (18.133,7.212) -- (20.889,7.490) -- (23.644,7.759) -- (26.400,8.010);
        \fill[tunedvae] (1.600,5.527) circle (0.54pt) (4.356,5.870) circle (0.54pt) (7.111,6.028) circle (0.54pt) (9.867,6.357) circle (0.54pt) (12.622,6.672) circle (0.54pt) (15.378,6.934) circle (0.54pt) (18.133,7.212) circle (0.54pt) (20.889,7.490) circle (0.54pt) (23.644,7.759) circle (0.54pt) (26.400,8.010) circle (0.54pt);
      \end{scope}
      \begin{scope}[shift={(135,7)}]
        \node[comparison label] at (14.0,17.7) {log-Mel L1 \(\downarrow\)};
        \draw[axis line] (0,14.5) -- (0,0) -- (28,0);
        \foreach \round in {1,...,10} {
          \pgfmathsetmacro{\roundx}{1.6+(28-3.2)*(\round-1)/9}
          \draw[axis line] (\roundx,0) -- (\roundx,-0.9);
          \node[tick label,anchor=north] at (\roundx,-1.1) {\round};
        }
        \draw[axis line] (0,0.000) -- (-0.7,0.000);
        \node[tick label,anchor=east] at (-0.85,0.000) {\(0.0\)};
        \draw[grid line] (0,4.833) -- (28,4.833);
        \draw[axis line] (0,4.833) -- (-0.7,4.833);
        \node[tick label,anchor=east] at (-0.85,4.833) {\(0.5\)};
        \draw[grid line] (0,9.667) -- (28,9.667);
        \draw[axis line] (0,9.667) -- (-0.7,9.667);
        \node[tick label,anchor=east] at (-0.85,9.667) {\(1.0\)};
        \draw[grid line] (0,14.500) -- (28,14.500);
        \draw[axis line] (0,14.500) -- (-0.7,14.500);
        \node[tick label,anchor=east] at (-0.85,14.500) {\(1.5\)};
        \draw[abstractink,line width=0.75pt] (1.600,2.942) -- (4.356,3.994) -- (7.111,4.964) -- (9.867,5.911) -- (12.622,6.858) -- (15.378,7.810) -- (18.133,8.766) -- (20.889,9.719) -- (23.644,10.661) -- (26.400,11.590);
        \fill[abstractink] (1.600,2.942) circle (0.54pt) (4.356,3.994) circle (0.54pt) (7.111,4.964) circle (0.54pt) (9.867,5.911) circle (0.54pt) (12.622,6.858) circle (0.54pt) (15.378,7.810) circle (0.54pt) (18.133,8.766) circle (0.54pt) (20.889,9.719) circle (0.54pt) (23.644,10.661) circle (0.54pt) (26.400,11.590) circle (0.54pt);
        \draw[tunedvae,line width=0.85pt] (1.600,3.640) -- (4.356,4.056) -- (7.111,4.400) -- (9.867,4.704) -- (12.622,4.973) -- (15.378,5.217) -- (18.133,5.444) -- (20.889,5.654) -- (23.644,5.852) -- (26.400,6.039);
        \fill[tunedvae] (1.600,3.640) circle (0.54pt) (4.356,4.056) circle (0.54pt) (7.111,4.400) circle (0.54pt) (9.867,4.704) circle (0.54pt) (12.622,4.973) circle (0.54pt) (15.378,5.217) circle (0.54pt) (18.133,5.444) circle (0.54pt) (20.889,5.654) circle (0.54pt) (23.644,5.852) circle (0.54pt) (26.400,6.039) circle (0.54pt);
      \end{scope}
    \end{scope}
    \node[inner sep=0pt] at ([yshift=1.5mm]current bounding box.south) {Reconstruction round};
  \end{tikzpicture}
  \caption{Video and audio fidelity relative to the source over ten VAE
    round trips on (a)~MTVEdit-Bench (350 clips) and
    (b)~\mbox{MTVEdit-Bench-H3} (200 clips). Fine-tuning reduces the
    degradation from round~1 to round~10 across all seven metrics. Each
    metric shares a vertical scale across datasets.}
  \label{fig:vae-reconstruction-comparison}
\end{figure}

\paragraph{Results.}
Fine-tuning improves all three video metrics at every round on both
benchmarks (Figure~\ref{fig:vae-reconstruction-comparison}). The fine-tuned
audio decoder starts with lower SNR and SI-SDR on both benchmarks, and
its first-round spectral errors are higher on MTVEdit-Bench-H3. It leads
on all four audio metrics from round~5 onward. At round~10, fine-tuning
raises PSNR and SI-SDR by 8.07\,dB and 3.77\,dB on MTVEdit-Bench and by
6.35\,dB and 2.87\,dB on MTVEdit-Bench-H3, respectively.

\subsection{Lossy MP4 Transcoding Across Turns}
\label{sec:inter-turn-handover}

We export H.264 at 24\,fps via x264, following the video settings of
Diffusers~0.40.0's \texttt{encode\_video}, with a default constant rate
factor (CRF) of 23. CRF~18 reduces quantization loss at export, typically
at a higher bitrate. Both readback paths decode H.264 frames with PyAV.
For \emph{standard RGB conversion}, we use FFmpeg's \texttt{libswscale}.
For \emph{high-precision RGB conversion}, we account for the signal range,
apply bilinear chroma upsampling, and round once to 8-bit RGB.\footnote{Exports
use 8-bit 4:2:0 H.264. The high-precision conversion uses double precision, with BT.709 when tagged and
BT.601 as the fallback. See the
\href{https://github.com/huggingface/diffusers/blob/v0.40.0/src/diffusers/utils/export_utils.py}{Diffusers export implementation}
and \href{https://github.com/mirror/x264/blob/master/common/base.c\#L376-L384}{x264 rate-control defaults}.}

\paragraph{Transcoding comparison.}
We decode all frames of the 350 MTVEdit-Bench source clips (5, 10, or
15 seconds) and center-crop and resize them to 768p, using
\(1344\times768\) for landscape or \(768\times1344\) for portrait.
The 200 MTVEdit-Bench-H3 clips retain their native 124 frames at
\mbox{\(1344\times768\)}.
The resulting RGB frames form the shared round-0 reference \(x_0\) for
each clip. On both datasets, we combine CRF~23 and~18 with standard or
high-precision RGB conversion over ten video-only MP4 export--readback cycles. Each
condition re-exports its own decoded frames with the remaining settings
fixed. At each round, we compute each clip's mean squared error against
\(x_0\) over all timestamp-aligned frames in full-range RGB \([0,1]\).
We average errors equally across clips within each dataset before
converting to PSNR.

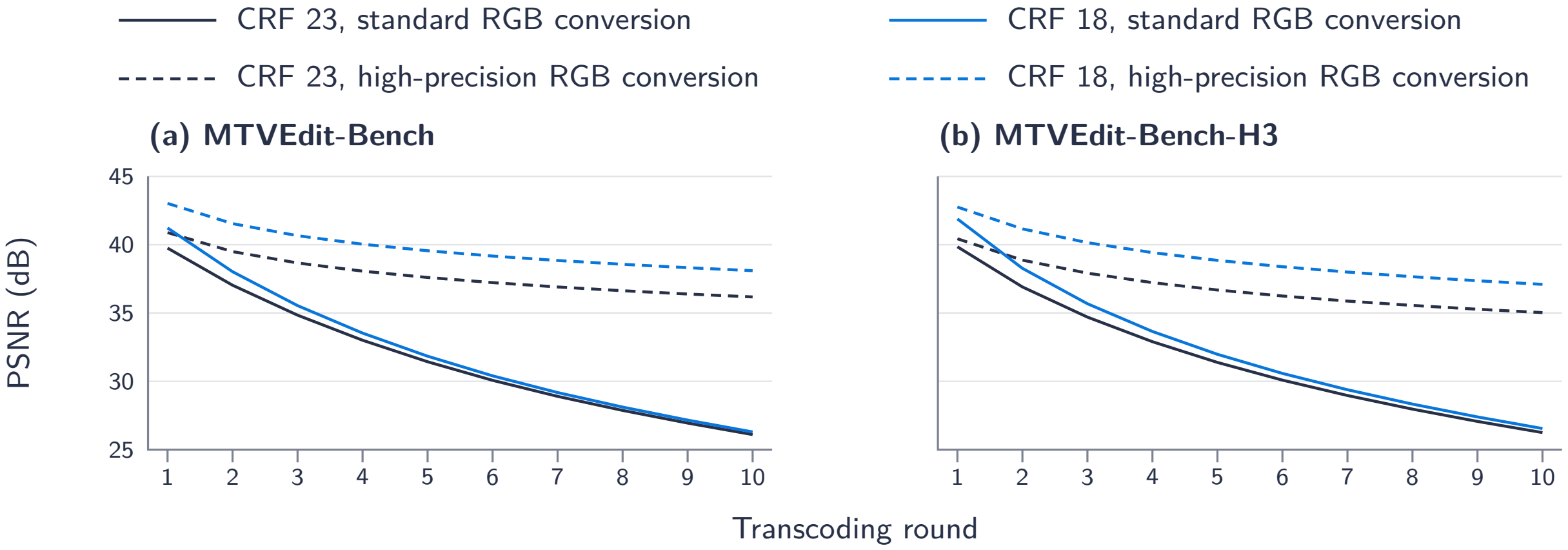
\begin{figure}[H]
  \centering
  \begin{tikzpicture}[x=1mm,y=1mm,font=\sffamily\small,text=abstractink,
    dataset title/.style={anchor=west,inner sep=0pt,font=\sffamily\small\bfseries},
    tick label/.style={font=\sffamily\scriptsize,inner sep=1pt}]
    \path[use as bounding box] (0,0) rectangle (165,59);
    \draw[draw=abstractink,solid,line width=0.85pt] (12,54) -- (22,54);
    \node[anchor=west,inner sep=0pt] at (24,54) {CRF 23, standard RGB conversion};
    \draw[draw=abstractink,densely dashed,line width=0.85pt] (12,48) -- (22,48);
    \node[anchor=west,inner sep=0pt] at (24,48) {CRF 23, high-precision RGB conversion};
    \draw[draw=accent!80!abstractink,solid,line width=0.85pt] (91,54) -- (101,54);
    \node[anchor=west,inner sep=0pt] at (103,54) {CRF 18, standard RGB conversion};
    \draw[draw=accent!80!abstractink,densely dashed,line width=0.85pt] (91,48) -- (101,48);
    \node[anchor=west,inner sep=0pt] at (103,48) {CRF 18, high-precision RGB conversion};
    \begin{scope}[shift={(15,10)}]
      \node[dataset title] at (0,32) {(a) MTVEdit-Bench};
      \draw[abstractink!13,line width=0.45pt] (0,0.000) -- (64,0.000);
      \node[tick label,anchor=east] at (-1,0.000) {25};
      \draw[abstractink!13,line width=0.45pt] (0,7.000) -- (64,7.000);
      \node[tick label,anchor=east] at (-1,7.000) {30};
      \draw[abstractink!13,line width=0.45pt] (0,14.000) -- (64,14.000);
      \node[tick label,anchor=east] at (-1,14.000) {35};
      \draw[abstractink!13,line width=0.45pt] (0,21.000) -- (64,21.000);
      \node[tick label,anchor=east] at (-1,21.000) {40};
      \draw[abstractink!13,line width=0.45pt] (0,28.000) -- (64,28.000);
      \node[tick label,anchor=east] at (-1,28.000) {45};
      \draw[abstractink!60,line width=0.6pt] (0,28) -- (0,0) -- (64,0);
      \draw[abstractink!60,line width=0.6pt] (2.000,0) -- (2.000,-1.3);
      \node[tick label,anchor=north] at (2.000,-1.5) {1};
      \draw[abstractink!60,line width=0.6pt] (8.667,0) -- (8.667,-1.3);
      \node[tick label,anchor=north] at (8.667,-1.5) {2};
      \draw[abstractink!60,line width=0.6pt] (15.333,0) -- (15.333,-1.3);
      \node[tick label,anchor=north] at (15.333,-1.5) {3};
      \draw[abstractink!60,line width=0.6pt] (22.000,0) -- (22.000,-1.3);
      \node[tick label,anchor=north] at (22.000,-1.5) {4};
      \draw[abstractink!60,line width=0.6pt] (28.667,0) -- (28.667,-1.3);
      \node[tick label,anchor=north] at (28.667,-1.5) {5};
      \draw[abstractink!60,line width=0.6pt] (35.333,0) -- (35.333,-1.3);
      \node[tick label,anchor=north] at (35.333,-1.5) {6};
      \draw[abstractink!60,line width=0.6pt] (42.000,0) -- (42.000,-1.3);
      \node[tick label,anchor=north] at (42.000,-1.5) {7};
      \draw[abstractink!60,line width=0.6pt] (48.667,0) -- (48.667,-1.3);
      \node[tick label,anchor=north] at (48.667,-1.5) {8};
      \draw[abstractink!60,line width=0.6pt] (55.333,0) -- (55.333,-1.3);
      \node[tick label,anchor=north] at (55.333,-1.5) {9};
      \draw[abstractink!60,line width=0.6pt] (62.000,0) -- (62.000,-1.3);
      \node[tick label,anchor=north] at (62.000,-1.5) {10};
      \draw[draw=abstractink,solid,line width=0.85pt] (2.000,20.652) -- (8.667,16.847) -- (15.333,13.780) -- (22.000,11.210) -- (28.667,9.007) -- (35.333,7.102) -- (42.000,5.461) -- (48.667,4.021) -- (55.333,2.724) -- (62.000,1.543);
      \draw[draw=abstractink,densely dashed,line width=0.85pt] (2.000,22.241) -- (8.667,20.294) -- (15.333,19.127) -- (22.000,18.292) -- (28.667,17.643) -- (35.333,17.116) -- (42.000,16.669) -- (48.667,16.284) -- (55.333,15.948) -- (62.000,15.648);
      \draw[draw=accent!80!abstractink,solid,line width=0.85pt] (2.000,22.716) -- (8.667,18.234) -- (15.333,14.759) -- (22.000,11.942) -- (28.667,9.576) -- (35.333,7.562) -- (42.000,5.850) -- (48.667,4.361) -- (55.333,3.028) -- (62.000,1.816);
      \draw[draw=accent!80!abstractink,densely dashed,line width=0.85pt] (2.000,25.232) -- (8.667,23.160) -- (15.333,21.922) -- (22.000,21.051) -- (28.667,20.381) -- (35.333,19.837) -- (42.000,19.383) -- (48.667,18.991) -- (55.333,18.646) -- (62.000,18.339);
    \end{scope}
    \begin{scope}[shift={(96,10)}]
      \node[dataset title] at (0,32) {(b) MTVEdit-Bench-H3};
      \draw[abstractink!13,line width=0.45pt] (0,0.000) -- (64,0.000);
      \draw[abstractink!13,line width=0.45pt] (0,7.000) -- (64,7.000);
      \draw[abstractink!13,line width=0.45pt] (0,14.000) -- (64,14.000);
      \draw[abstractink!13,line width=0.45pt] (0,21.000) -- (64,21.000);
      \draw[abstractink!13,line width=0.45pt] (0,28.000) -- (64,28.000);
      \draw[abstractink!60,line width=0.6pt] (0,28) -- (0,0) -- (64,0);
      \draw[abstractink!60,line width=0.6pt] (2.000,0) -- (2.000,-1.3);
      \node[tick label,anchor=north] at (2.000,-1.5) {1};
      \draw[abstractink!60,line width=0.6pt] (8.667,0) -- (8.667,-1.3);
      \node[tick label,anchor=north] at (8.667,-1.5) {2};
      \draw[abstractink!60,line width=0.6pt] (15.333,0) -- (15.333,-1.3);
      \node[tick label,anchor=north] at (15.333,-1.5) {3};
      \draw[abstractink!60,line width=0.6pt] (22.000,0) -- (22.000,-1.3);
      \node[tick label,anchor=north] at (22.000,-1.5) {4};
      \draw[abstractink!60,line width=0.6pt] (28.667,0) -- (28.667,-1.3);
      \node[tick label,anchor=north] at (28.667,-1.5) {5};
      \draw[abstractink!60,line width=0.6pt] (35.333,0) -- (35.333,-1.3);
      \node[tick label,anchor=north] at (35.333,-1.5) {6};
      \draw[abstractink!60,line width=0.6pt] (42.000,0) -- (42.000,-1.3);
      \node[tick label,anchor=north] at (42.000,-1.5) {7};
      \draw[abstractink!60,line width=0.6pt] (48.667,0) -- (48.667,-1.3);
      \node[tick label,anchor=north] at (48.667,-1.5) {8};
      \draw[abstractink!60,line width=0.6pt] (55.333,0) -- (55.333,-1.3);
      \node[tick label,anchor=north] at (55.333,-1.5) {9};
      \draw[abstractink!60,line width=0.6pt] (62.000,0) -- (62.000,-1.3);
      \node[tick label,anchor=north] at (62.000,-1.5) {10};
      \draw[draw=abstractink,solid,line width=0.85pt] (2.000,20.788) -- (8.667,16.673) -- (15.333,13.581) -- (22.000,11.062) -- (28.667,8.937) -- (35.333,7.123) -- (42.000,5.549) -- (48.667,4.151) -- (55.333,2.893) -- (62.000,1.749);
      \draw[draw=abstractink,densely dashed,line width=0.85pt] (2.000,21.609) -- (8.667,19.418) -- (15.333,18.084) -- (22.000,17.113) -- (28.667,16.358) -- (35.333,15.744) -- (42.000,15.223) -- (48.667,14.778) -- (55.333,14.388) -- (62.000,14.042);
      \draw[draw=accent!80!abstractink,solid,line width=0.85pt] (2.000,23.643) -- (8.667,18.579) -- (15.333,14.953) -- (22.000,12.109) -- (28.667,9.770) -- (35.333,7.812) -- (42.000,6.139) -- (48.667,4.668) -- (55.333,3.353) -- (62.000,2.164);
      \draw[draw=accent!80!abstractink,densely dashed,line width=0.85pt] (2.000,24.859) -- (8.667,22.621) -- (15.333,21.210) -- (22.000,20.191) -- (28.667,19.393) -- (35.333,18.744) -- (42.000,18.197) -- (48.667,17.720) -- (55.333,17.306) -- (62.000,16.936);
    \end{scope}
    \node[rotate=90] at (2,24) {PSNR (dB)};
    \node at (87.5,1.7) {Transcoding round};
  \end{tikzpicture}
  \caption{RGB PSNR relative to the preprocessed source over ten MP4 round
    trips on (a)~MTVEdit-Bench (350 clips) and
    (b)~\mbox{MTVEdit-Bench-H3} (200 clips). CRF~18 with high-precision RGB conversion
    achieves the highest PSNR at every round on both datasets. The panels
    share a vertical scale.}
  \label{fig:mp4-transcoding-psnr}
\end{figure}

\paragraph{Results.}
After ten export--readback cycles at CRF~23, switching from the standard RGB
conversion path to the full high-precision path raised PSNR by 10.08\,dB on
MTVEdit-Bench and 8.78\,dB on MTVEdit-Bench-H3
(Figure~\ref{fig:mp4-transcoding-psnr}). Keeping the standard path and
lowering CRF from~23 to~18 yielded smaller gains of 0.20\,dB and 0.30\,dB,
respectively.

\subsection{Mask-Guided Inference for Local Edits}
\label{sec:mask-guided-inference}
For local video edits, we can use an inpainting-style update at each
denoising step~\cite{lugmayr2022repaint}. After predicting the clean video
latent and before the sampler update, we restore the current turn's input
latent outside the edit region.\footnote{Revelio preserves unedited latent
tokens~\cite{lin2026revelio}, while Ideogram~4.6 dev~\cite{ideogram2026}
uses Snapback to restore RGB pixels after decoding.} The turn's input latent
\(V\) and spatiotemporal edit mask \(M\) stay fixed throughout the turn.
\(M=1\) marks editable locations, \(M=0\) marks preserved locations, and
intermediate values feather the boundary. At step \(k\), we blend the
predicted clean latent \(\widehat Z_k\) with \(V\), broadcasting \(M\)
across latent channels.
\begin{equation}
  \widehat Z_k^{\mathrm{blend}} = M\odot\widehat Z_k + (1-M)\odot V.
  \label{eq:mtvedit-inference-mask}
\end{equation}
The sampler uses the blended prediction for its update. At the final step,
the blended clean latent equals \(V\) wherever \(M=0\).
Masks derived from clean-latent differences (\texttt{x0\_diff}), SAM~3
tracks~\cite{carion2025sam3}, or edit-conditioned attention maps can be
mapped to the video latent grid. Temporal stabilization and edge
feathering help reduce boundary flicker.

\section{Conclusion}
Video and audio quality can deteriorate across successive edits even
when the requested changes succeed. We use separate controls to probe
how repeated VAE reconstruction, unintended changes during diffusion
transformer editing, and lossy media transcoding contribute to drift.
MTVEdit-Bench tracks editing success and audio-visual quality at each
turn and measures how often every edit in a chain succeeds. To limit
drift introduced by the editing model, MTVEdit uses On-Policy Masked
Distillation to train the model on its own multi-turn outputs.

We evaluated MTVEdit on 20 five-second local visual editing chains from
MTVEdit-Bench and all 200 chains from MTVEdit-Bench-H3. Across both test
sets and chain lengths, MTVEdit consistently improved audio-visual quality
retention over H3--Pika, with larger gains on ten-turn chains. These gains
persisted even when both models completed every requested edit. Although
trained on five-turn rollouts, MTVEdit also reduced cumulative audio-visual
drift over ten consecutive Keep edits on both test sets.

For workflows that pass rendered clips between turns, fine-tuning the
VAE decoders improved video and audio reconstruction after ten round trips.
After ten MP4 transcoding cycles, switching to high-precision RGB conversion
during readback improved PSNR more than lowering CRF alone. With access
to the sampler, a mask can also restore input latents outside the edit
region at each denoising step.

\textbf{Limitations and Future Work.} Our current training strategy involves
a trade-off between quality preservation and editing success. Future work
will explore how to improve editing responsiveness while retaining the
gains in audio-visual quality. Our training
and main editing experiments cover local visual edits with soundtrack
preservation. Global visual edits and requested changes to audio require
separate evaluation. MTVEdit-Bench uses clips generated by Seedance~2.5
and MTVEdit-Bench-H3 uses clips generated by MiniMax-H3. Both use English
instructions and five- or ten-turn chains. We plan to evaluate real footage
and longer chains of 20 or 50 turns, and to extend reference-guided edits
beyond a single still image to video, audio, and multiple references per turn.
In informal observations, degradation appeared most pronounced in unedited
regions, and some degraded clips looked better after a style change or
large-scale background replacement. We plan to test where these changes
occur and what accounts for the apparent recovery.

\section*{Contributors}
\begingroup
\renewcommand{\thefootnote}{\textdagger}
\PaperAuthors{\footnote{Corresponding author and project lead.}}\par
\endgroup

\end{document}